\documentclass[pdflatex,sn-nature]{sn-jnl}
\usepackage{graphicx}%
\usepackage{amsmath,amssymb,amsfonts}%
\usepackage{amsthm}%
\usepackage{bm}%
\usepackage{dsfont}
\usepackage{mathrsfs}%
\usepackage[title]{appendix}%
\usepackage{xcolor}%
\usepackage{textcomp}%
\usepackage{manyfoot}%
\usepackage{booktabs}%
\usepackage{algorithm}%
\usepackage{algorithmicx}%
\usepackage{algpseudocode}%
\usepackage{listings}%
\usepackage{enumitem}
\usepackage{verbatim}
\usepackage{epsfig}
\usepackage{epstopdf}
\usepackage{helvet}
\usepackage{courier}
\usepackage{upgreek}
\usepackage[bottom]{footmisc}% places footnotes at page bottom
\usepackage{longtable}

\usepackage{geometry}            % For setting page margins
\newtheorem*{theorem*}{Theorem}
\newtheorem{theorem}{Theorem}%  meant for continuous numbers

\newtheorem{proposition}{Proposition}% to get separate numbers for theorem and proposition etc.

\newtheorem{assumption}{Assumption}

\makeatletter
\def\paragraphfont{\reset@font\fontfamily{\rmdefault}\fontsize{10bp}{12bp}\bfseries\selectfont\raggedright}

\renewcommand\paragraph{\@startsection{paragraph}{4}{\z@}%
                                      {-12pt \@plus -4pt \@minus-2pt}% Space before
                                      {3pt}% Space after (positive = new line)
                                      {\paragraphfont}}
\def\Authorfont{\reset@font\fontsize{11bp}{13.5bp}\selectfont\boldmath\centering}
\makeatother

\graphicspath{{picture/}} % picture folder

\begin{document}

\title[Local Learning Stability of Large-Scale OAL Systems]
{Localized Hebbian Learning Stability of Large-Scale On-line Active Learning Systems}

\author[1,4,*]{Shuiwen Shen}
\author[2]{Xiaodong Zhu}
\author[2]{Honglei Zhang}
\author[4]{Shangdong Yang}
\author[2]{\protect\\ Yan Xiao}
\author[3]{Qiong-zhong Chen}
\author[1]{Zhihui Lin}
\author[1]{Shubao Zhang}

\affil[1]{School of Mechanical and Automotive Engineering, Xiamen University of Technology, Xiamen, 361024, China}
\affil[2]{Anhui Zhijie New Energy Vehicle, Wuhu, Anhui, 241000, China}
\affil[3]{Global Technology Centre, GKN Aerospace Service Limited, Bristol BS34 6FB, United Kingdom}
\affil[4]{State Innovative Centre for Automotive Electric Driving at Xiamen, Xiamen, Fujian, 361010, China}
\affil[*]{2023000085@xmut.edu.cn}

\abstract {\hyphenpenalty=10000\exhyphenpenalty=10000\relax Localising prediction error transforms the stability analysis of deep online learning from a globally coupled problem into one defined at the level of individual layers. This matters for deployed systems such as autonomous vehicles and robots, where sensory conditions change continuously and labelled targets are unavailable at run time. In conventional adaptation driven by error signals, an output residual must travel through many nonlinear layers before internal parameters can be updated, making convergence difficult to certify. This paper develops a local stability theory for online active learning systems in which each layer is corrected by its own mismatch. The local mismatch decouples the hierarchy, assigns each layer a Lyapunov energy that cannot increase, and extends stability from one representative layer to the entire system. A network based on predictive coding provides a concrete realisation: states in higher layers generate descending predictions for lower layers, where local errors are evaluated against ascending feedforward estimates. Through variational free energy minimisation, the same construction separates rapid representation inference from slower parameter learning and links prior protection to the Fisher metric. With strictly monotonic activations in hidden layers and sensing that evolves continuously in time, the resulting stability certificate remains independent of network depth and parameter count.
}


\maketitle

\thispagestyle{empty}

% =========================================================
% Introduction
% =========================================================
\section{Introduction}
\label{sec:intro}

Deep learning systems are increasingly expected to operate outside the fixed conditions under which they were trained. In autonomous driving, robotics, and other embodied settings, the data stream changes continuously, labels are rarely available at the moment of operation, and the model must correct itself from prediction errors rather than from supervised targets. This requirement turns online adaptation into a stability problem. A deployed system must remain plastic enough to track a changing environment, but stable enough that its internal parameters do not oscillate or erase previously acquired structure.

The difficulty is amplified in large layered networks. Conventional error-based adaptation forms a residual at the output and transmits it backward through the hierarchy. The update at an early layer then depends on downstream Jacobians, nonlinear activations, and the state of later layers. This coupling makes the learning law global rather than local. A change at one layer is entangled with the rest of the network. Such a construction can be effective in offline training, but it is hard to use as a stability certificate for a system that keeps learning during deployment.

We show that this stability problem can be made local. The central idea is to replace the reconstructed terminal residual of each layer by a mismatch formed directly at the same layer. If a layer has access to a latent target, its parameters can be corrected by a local Hebbian-like law using only quantities available at the layer. The term is used here in the predictive-coding sense. The weight update is the product of a presynaptic activity term and a local postsynaptic prediction error, rather than a global backpropagated residual \cite{rao1999predictive,whittington2017approximation,lillicrap2020backpropagation}. Once the error is local, the hierarchy decomposes into a family of structurally identical learning loops. A Lyapunov argument can then be written for one generic layer and lifted to the whole network by the isomorphism of the architecture.

The remaining question is how such latent layer targets can be obtained. We address this through predictive coding, in which a backward generative map supplies top-down targets, the forward network supplies bottom-up predictions, and their difference defines the local mismatch \cite{rao1999predictive,friston2009theory,friston2010Brain}. The phrase online active learning is used in this paper for this continuous, prediction-error-driven self-correction process, not for pool-based query selection in classical active learning \cite{ren2021survey}. The construction turns the hypothetical local target into a computable quantity and connects the engineering stability analysis with variational free-energy minimisation. In the resulting architecture, a fast inference loop adjusts layer representations, whereas a slower learning loop updates structural parameters.

This positioning is distinct from several neighbouring lines of work. Predictive-coding networks, PredNet-style video models, target propagation, feedback alignment, and equilibrium propagation all use local or alternative credit-assignment mechanisms to reduce the dependence on ordinary backpropagation \cite{lotter2017deep,bengio2014auto,lee2015difference,lillicrap2016random,scellier2017equilibrium,millidge2022predictive}. Those works primarily establish computational architectures, learning rules, or approximation relations to backpropagation. The present paper uses predictive coding more narrowly: it is a computable way to generate layer-wise targets for an online learner. The contribution is a control-theoretic Lyapunov stability certificate for the resulting local adaptation law, rather than a new predictive-coding architecture or a new video-prediction model.

The paper makes three main contributions. First, it proves that local mismatches decouple the parameter laws of different layers and give each layer an independently non-increasing Lyapunov energy. Second, it shows that a predictive-coding-style network realises the required local targets and that the global variational energy is the sum of the local energies. Third, it interprets the same local landscape through the Fisher information metric, explaining how natural-gradient scaling and timescale separation protect prior parameters during continued adaptation. Across these results, the stability condition reduces to an architectural requirement that the hidden-layer activation functions must be strictly monotonic on their operating domains.

The scope of the analysis is deliberately bounded. The theory is stated in continuous time and assumes a differentiable sensory stream. It treats the ideal parameter as a slowly varying trajectory rather than as a fixed offline optimum, which matches non-stationary deployment but leaves discrete-time and finite-precision implementation as separate questions. The purpose of the paper is therefore not to introduce another training heuristic, but to give a stability certificate for a class of local online learning architectures.

The remainder of the paper develops this argument in stages. Section~\ref{sec:prelim} defines the layered online learner and the terminal-error construction that the local theory replaces. Section~\ref{sec:local} introduces the layer-wise mismatch and proves the local decoupling and Lyapunov results. Section~\ref{sec:pc} realises the latent targets with predictive coding. Section~\ref{sec:vfe} identifies the corresponding variational free energy and proves hierarchical stability. Section~\ref{sec:geometry} studies the Fisher geometry of the local landscape and its implication for catastrophic forgetting.

% =========================================================
% Problem Formulation and Preliminaries
% =========================================================
\section{Problem Formulation and Preliminaries}
\label{sec:prelim}

This section fixes the notation of the layered online learner whose local stability is analysed in the remainder of the paper. It places the learner within the family of OAL frameworks, and records the architecture, the local sensitivities, and the reconstructed terminal residual that the local mismatch will replace.

\subsection{Structured online learning system}
\label{sec:prelim_system}

The Online Active Learning (\textbf{OAL}) framework replaces the physics-based dynamic model of classical adaptive control with a layered neural representation whose parameters are corrected continuously by a prediction error. The physical world is treated as a dynamic system whose internal state $\mathbf{s}$ is excited by the stimuli $\mathbf{x}$, namely $\dot{\mathbf{s}}=f(\mathbf{s},\mathbf{x})$, and which produces the measurable signal $\mathbf{y}=g(\mathbf{s})$. The predictive model is the deep network
\begin{equation}
  \hat{\mathbf{y}}={f\mathbb{NN}}_\mathrm{dl}(\mathbf{x},\bm{\uptheta})
  \label{eqn_gDL}
\end{equation}
parameterised by the complete weight suite $\bm{\uptheta}$. The model is a hierarchy of $n$ layers,
\begin{equation}
\begin{array}{rcl}
  \mathbf{z}^{[i]} & = & \bm{\uptheta}^{[i,i-1]} \mathbf{y}^{[i-1]} \\
  \mathbf{y}^{[i]} & = & g_i(\mathbf{z}^{[i]})
\end{array}
\label{eqn_DLArch}
\end{equation}
with $i\in\{1,2,\cdots,n\}$. The latent states $\mathbf{z}^{[i]}$ and internal outputs $\mathbf{y}^{[i]}$ are vectors whose dimension commonly exceeds several thousands, and the sequential composition of the resulting manifolds follows the Markov property of information processing: the manifold at layer $i$ depends only on the manifold at layer $i-1$, and not on the layers that follow \cite{rao1999predictive}. Each transition is governed by the learnable parameter matrix $\bm{\uptheta}^{[i,i-1]}$ --- abbreviated as $\bm{\uptheta}^{[i]}$ throughout --- together with the nonlinear activation $g_i$. Because the same primitive is repeated at every layer, the information-processing architecture is \emph{structurally isomorphic} across the network.

\begin{figure}[!htbp]
	\centering
	\includegraphics[width=\textwidth]{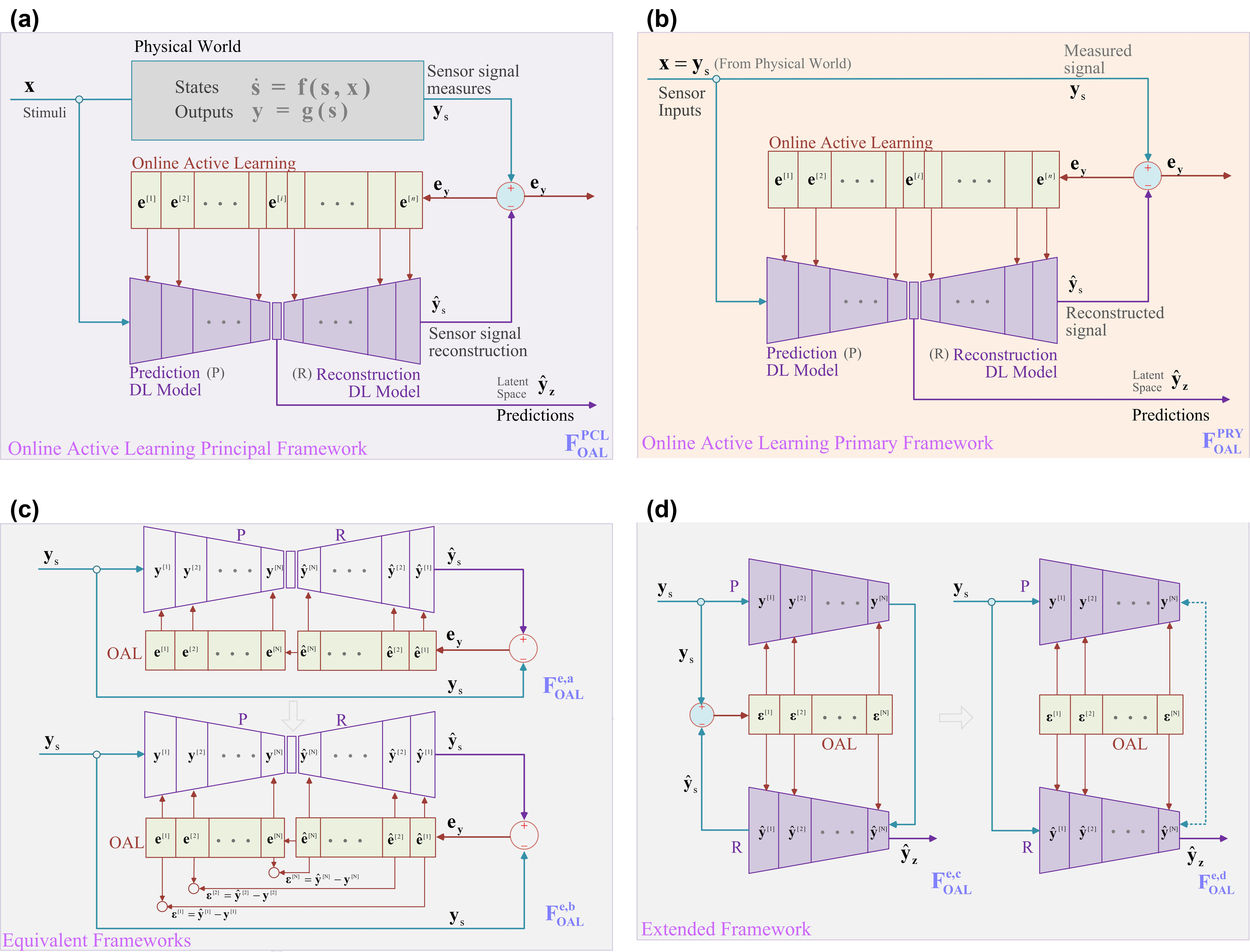}
	\caption{Progression from terminal-error OAL to the extended local framework. \textbf{(a,b)} The principal and primary frameworks establish the terminal-error loop. \textbf{(c)} The equivalent forms expose the corresponding layer quantities. \textbf{(d)} The extended forms replace terminal-error transport by local residual formation. The right-hand extended form is the architecture used in the sequel: $\hat{\mathbf{y}}^{[i]}$ is supplied recursively by the backward branch and compared with $\mathbf{y}^{[i]}$, so the layer update is driven by $\bm{\epsilon}^{[i]}$ rather than by a terminal error propagated through the whole network.}
	\label{fig:OAL_frameworks}
\end{figure}

Figure~\ref{fig:OAL_frameworks} summarises the framework progression used in this paper. Figures~\ref{fig:OAL_frameworks}a and~\ref{fig:OAL_frameworks}b only establish the starting point: the principal OAL framework is reduced to the practical primary loop in which the measured signal $\mathbf{y}_s$ is reconstructed as $\hat{\mathbf{y}}_s$, giving the terminal error $\mathbf{e}_y$.

Figure~\ref{fig:OAL_frameworks}c briefly rewrites the same terminal-error correction at paired prediction--reconstruction depths, making the layer quantities $\bm{\epsilon}^{[i]}$ visible without yet changing the underlying source of the correction.

Figure~\ref{fig:OAL_frameworks}d is the central form for the analysis below. Its left panel is the transitional extended form: it still uses the measured--reconstructed comparison, but the OAL block now acts through layer-wise residuals rather than through a single global correction. Its right panel is the form used in the sequel. The backward branch supplies the layer target recursively, represented by the dashed return path from the deeper predictive state to the matched reconstructed state. At layer $i$, the predictive state $\mathbf{y}^{[i]}$ and the backward-supplied target $\hat{\mathbf{y}}^{[i]}$ are compared at the same depth, producing the local residual $\bm{\epsilon}^{[i]}$. The update of layer $i$ is therefore driven by information available at that layer, rather than by transporting $\mathbf{e}_y$ through all downstream Jacobians. This is the architectural step that makes the local stability analysis and the predictive-coding realisation possible.

The analysis below is therefore written for the extended prediction--reconstruction pair of Fig.~\ref{fig:OAL_frameworks}d. It keeps $\mathcal{P}$ and $\mathcal{R}$, but pairs their layers so that the error no longer has to be transmitted from the output. The prediction model $\mathcal{P}$ maps the measured sensory signal $\mathbf{y}_s$ into the internal representations $\mathbf{y}^{[1]},\mathbf{y}^{[2]},\ldots,\mathbf{y}^{[n]}$. The reconstruction model $\mathcal{R}$ mirrors this layer structure in the reverse direction; read as the generative counterpart of $\mathcal{P}$, its layer that mirrors layer $i$ of $\mathcal{P}$ produces the reconstructed state $\hat{\mathbf{y}}^{[i]}$, giving $\hat{\mathbf{y}}^{[1]},\hat{\mathbf{y}}^{[2]},\ldots,\hat{\mathbf{y}}^{[n]}$. In compact notation, this dual form reads
\begin{equation}
  \mathcal{P}: \quad \mathbf{y}^{[i]} = g_i(\bm{\uptheta}^{[i]}\mathbf{y}^{[i-1]}),
  \qquad
  \mathcal{R}: \quad \mathbf{y}_*^{[i]} =
  f_{\mathbb{NN}, i+1}^{*}(\mathbf{y}_*^{[i+1]},\bm{\Phi}^{[i+1]}),
  \label{eqn_PR_DualFramework}
\end{equation}
where the reconstructed state $\hat{\mathbf{y}}^{[i]}$ is written as the latent target $\mathbf{y}_*^{[i]}$ in the analysis below. The Online Active Learning block then compares $\mathcal{P}$ and $\mathcal{R}$ at matched layers,
\begin{equation}
  \bm{\epsilon}^{[i]} = \mathbf{y}_*^{[i]}-\mathbf{y}^{[i]},
  \label{eqn_DualFramework_LocalError}
\end{equation}
instead of converting the single terminal error $\mathbf{e}_y$ of Fig.~\ref{fig:OAL_frameworks}b into $\mathbf{e}^{[1]},\ldots,\mathbf{e}^{[n]}$. The block then performs error evaluation and correction locally at every depth, with $\mathcal{R}$ supplying the layer-wise targets. This is the predictive-coding view used later in the paper, and the dual form is the bridge between the framework progression of Fig.~\ref{fig:OAL_frameworks} and the predictive-coding realisation of Section~\ref{sec:pc}.

The parameter suite of~\eqref{eqn_gDL} is the tensor
\[
\bm{\uptheta} = [\bm{\uptheta}^{[1]}, \bm{\uptheta}^{[2]}, \cdots, \bm{\uptheta}^{[i]}, \cdots \bm{\uptheta}^{[n]} ]^T
\]
where $\bm{\uptheta}^{[i]}$ denotes the parameters of the $i$-th layer. The formulation generalises to Convolutional Neural Networks and Transformer architectures, which can be treated mathematically as sparse variants of $\bm{\uptheta}^{[i]}$. The matrix $\bm{\uptheta}^{[i]}$ is decomposed as
\begin{equation}
\bm{\uptheta}^{[i]} =
[\bm{\uptheta}_1^{[i]}, \bm{\uptheta}_2^{[i]}, \cdots, \bm{\uptheta}_k^{[i]}, \cdots \bm{\uptheta}_{n_i}^{[i]} ]^T
\label{eqn_Theta_Matrix}
\end{equation}
in which $n_i$ indicates the width of the corresponding layer and $\bm{\uptheta}_k^{[i]}$ the weight vector of the $k$-th node of the $i$-th layer. The deviation of the current parameter from the ideal target $\bm{\uptheta}^{*}$, which captures the external world perfectly, is
\begin{equation}
  \delta\bm{\uptheta} = \bm{\uptheta}^{*}-\bm{\uptheta}
  \label{eqn_DTheta}
\end{equation}
with equivalent definitions for $\delta\bm{\uptheta}^{[i]}$ and $\delta\bm{\uptheta}_k^{[i]}$. The ideal parameter is understood throughout as a slowly varying trajectory $\bm{\uptheta}^{*}(t)$ rather than a fixed point, which is the appropriate notion for an environment that is itself non-stationary.

\subsection{Local sensitivities and the reconstructed terminal residual}
\label{sec:prelim_error}

Let $\textbf{y}_s$ and $\hat{\textbf{y}}_s$ denote the measured and reconstructed signals of the primary framework in Fig.~\ref{fig:OAL_frameworks}b, both realised from the same sensory channel, so that the input of the model coincides with the measurement, $\mathbf{x}=\mathbf{y}_s$. The instantaneous tracking error is
\begin{equation}
  \textbf{e}_y  =  \textbf{y}_s - \hat{\textbf{y}}_s  \equiv \textbf{e}_s
\label{eqn_APErrFun}
\end{equation}
The two sensitivity operators of layer $i$ are
\begin{equation}
   \textbf{J}_y^{[i,i+1]} = {\partial \mathbf{y}^{[i+1]}}/{\partial \mathbf{y}^{[i]}}
   \label{eqn_OAL_JCBY}
\end{equation}
and
\begin{equation}
   \textbf{J}_\uptheta^{[i]} = \partial{\mathbf{y}^{[i]}}/\partial\bm{\uptheta}^{[i]}
   \label{eqn_OAL_JCBT}
\end{equation}
where $\textbf{J}_y^{[i,i+1]}$ is written simply as $\textbf{J}_y^{[i]}$ wherever the adjacent layer is unambiguous. In a terminal-error construction the residual~\eqref{eqn_APErrFun} is transmitted back into the network as a sequence of reconstructed errors $\mathbf{e}^{[1]},\mathbf{e}^{[2]},\cdots,\mathbf{e}^{[n]}$ through the adjacent state Jacobians,
\begin{equation}
   \textbf{e}^{[i]}  = \textbf{J}_y^{[i]} \textbf{e}^{[i+1]}
   \label{eqn_OAL_BP}
\end{equation}
or, accumulated along the backward path,
\begin{equation}
  \mathbf{e}^{[i]} = \prod_{k=i}^{n} \textbf{J}_y^{[k]} \mathbf{e}_{y}
  \label{eqn_ErrConstruct}
\end{equation}
The associated continuous-time parameter law is
\begin{equation}
  \dot{\bm{\uptheta}}^{[i]}= \lambda_i \textbf{J}_\uptheta^{[i]} \mathbf{e}^{[i]}
  \label{eqn_Theta_Dyn}
\end{equation}
where $\lambda_i$ is the learning rate of layer $i$. Equation~\eqref{eqn_Theta_Dyn} is the law whose driving residual the local construction of Section~\ref{sec:local} replaces by a mismatch formed entirely at layer $i$.

\begin{figure}[!htbp]
	\centering
	\includegraphics[width=\textwidth]{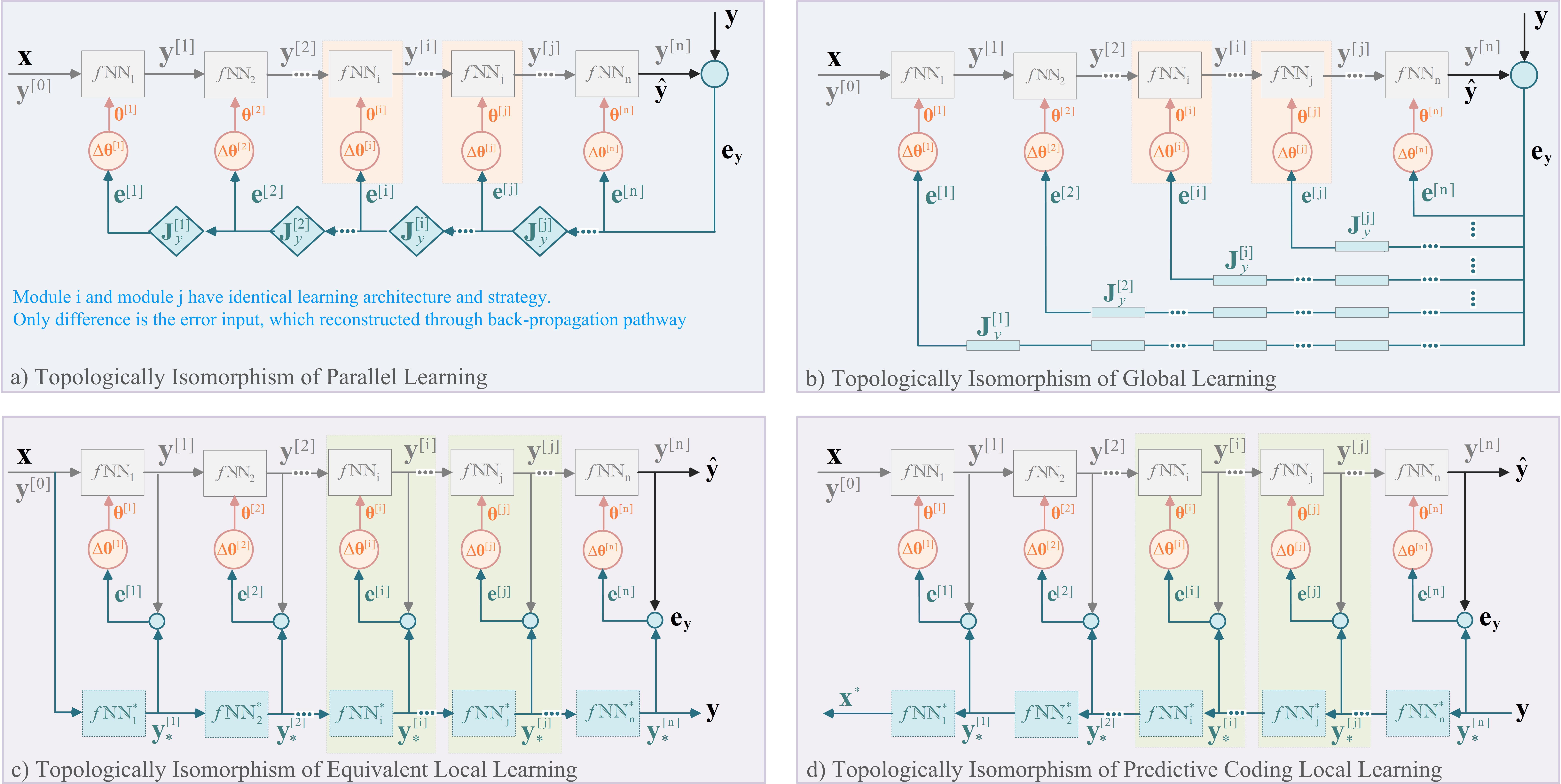}
	\caption{Topologically Isomorphism of learning. (a) Topologically Isomorphism of Parallel Learning: the residual $\mathbf{e}_y$ is passed back layer by layer through the Jacobians $\mathbf{J}_y^{[i]}$. (b) Topologically Isomorphism of Global Learning: each layer error is obtained from $\mathbf{e}_y$ through the accumulated Jacobian product. In (a) and (b), module $i$ and module $j$ have identical learning architecture and strategy, and the only difference is the error input, which is reconstructed through the back-propagation pathway. (c) Topologically Isomorphism of Equivalent Local Learning, the construction analysed in this paper: a hypothetical reference network supplies a latent target at each layer, and the mismatch formed at that layer drives a strictly local update. (d) Topologically Isomorphism of Predictive Coding Local Learning, the predictive-coding realisation of (c), in which the same targets are generated by a backward map whose weights are the transpose of the forward ones.}
	\label{fig:IsomorphismOAL}
\end{figure}

This terminal-error construction is the one used by the primary framework of Fig.~\ref{fig:OAL_frameworks}b before the local extension of Fig.~\ref{fig:OAL_frameworks}d is introduced. The upper row of Fig.~\ref{fig:IsomorphismOAL} shows its two forms. In the Parallel Learning of Fig.~\ref{fig:IsomorphismOAL}a, the residual $\mathbf{e}_y$ is passed back layer by layer through the Jacobians $\mathbf{J}_y^{[i]}$, as in~\eqref{eqn_OAL_BP}. In the Global Learning of Fig.~\ref{fig:IsomorphismOAL}b, each layer error is obtained directly from $\mathbf{e}_y$ through the accumulated Jacobian product of~\eqref{eqn_ErrConstruct}. In both, module $i$ and module $j$ have identical learning architecture and strategy; the only difference is the error input, which is reconstructed through the back-propagation pathway. The lower row shows the Equivalent Local Learning and the Predictive Coding Local Learning, the local counterparts developed in Sections~\ref{sec:local} and~\ref{sec:pc}, in which this reconstructed input is replaced by a mismatch formed at the layer itself.

\subsection{Standing assumptions}
\label{sec:prelim_assumptions}

The following conditions are maintained throughout. Each of them is verifiable from the network architecture or from the statistics of the sensory stream, and each is invoked explicitly where it is required.

\begin{assumption}[Strict monotonicity]
\label{asm_mono}
Every activation function $g_i$ of the network is strictly monotonic, hence a local diffeomorphism on its operating domain, with derivative bounded away from zero on that domain.
\end{assumption}

\begin{assumption}[Differentiable sensory stream]
\label{asm_stream}
The incoming sensory stream is continuous in time, hence differentiable. This is the online counterpart of the discrete, generally non-differentiable, sampling from a labelled dataset that characterises offline training.
\end{assumption}

Assumption~\ref{asm_mono} is the architectural condition on which every subsequent stability statement rests; the lower bound on the slope is used only where a quantitative definiteness of the local Jacobian is required. Assumption~\ref{asm_stream} is implicit in every continuous-time law written below; its discrete-time counterpart is discussed in Section~\ref{sec:concl}.

% =========================================================
% Localized Error and Layer-wise Decoupling
% =========================================================
\section{Localized Error and Layer-wise Decoupling}
\label{sec:local}

Inspired by the observation that a node-level analysis already isolates a rank-one regressor at each synapse, this section replaces the reconstructed residual~\eqref{eqn_ErrConstruct} of layer $i$ by a mismatch that is formed entirely at layer $i$.

\subsection{Local error and the hypothetical reference network}
\label{sec:local_error}

A hypothetical reference network is introduced to generate an ideal latent output $\mathbf{y}_*^{[i]}$ for the predicted $\mathbf{y}^{[i]}$, for every $i\in\{1,2,\dots,n\}$. The resulting local error vector, illustrated in Fig.~\ref{fig:IsomorphismOAL}c, is
\begin{equation}
 \bm{\epsilon}^{[i]} = \mathbf{y}_*^{[i]} - \mathbf{y}^{[i]}
 \label{eqn_ErrFunc_Local}
\end{equation}
This is the local counterpart of the reconstructed terminal residual~\eqref{eqn_ErrConstruct}. Because $\mathbf{y}_*^{[i]}$ and $\mathbf{y}^{[i]}$ both live at layer $i$, the mismatch~\eqref{eqn_ErrFunc_Local} does not route through any downstream Jacobian, and the parameter law of layer $i$ becomes strictly local: it depends only on quantities available at that layer. The architecture that results is isomorphic across all layers, as shown in Fig.~\ref{fig:IsomorphismOAL}c.

The reference network is a theoretical device rather than a practical one. An omniscient network that already captured every feature of the external world would render empirical learning obsolete, so the construction of this section is not proposed as a deployable architecture. What it does provide is a clean isolation of the stability mechanism: once the error is local, interdependent feedback pathways are eliminated and learning is decentralised. The predictive-coding realisation of Section~\ref{sec:pc} then replaces the hypothetical targets $\mathbf{y}_*^{[i]}$ by quantities that can actually be computed.

\begin{proposition}[Layer-wise decoupling by local error]
\label{prop_local_decoupling}
Let the parameter law of layer $i$ be driven by the local mismatch~\eqref{eqn_ErrFunc_Local} rather than by the reconstructed residual~\eqref{eqn_ErrConstruct}. Then the law of layer $i$ is independent of every layer $k\neq i$, and the stability of the hierarchy reduces to the stability of its constituent layers.
\end{proposition}

The dynamical form of the local law is
\begin{equation}
  \dot{\bm{\uptheta}}^{[i]}= \lambda_i \textbf{J}_\uptheta^{[i]} \bm{\epsilon}^{[i]}
  \label{eqn_ThetaUpdate_Local}
\end{equation}
which is~\eqref{eqn_Theta_Dyn} with $\mathbf{e}^{[i]}$ replaced by $\bm{\epsilon}^{[i]}$. Because the right-hand side of~\eqref{eqn_ThetaUpdate_Local} contains no quantity from any other layer, the $n$ copies of this law are mutually independent, and Proposition~\ref{prop_local_decoupling} follows at once.

\subsection{Local Lyapunov energy}
\label{sec:local_lyapunov}

Independence of the layers makes a local energy argument available. Define the quadratic energy of layer $i$ by
\begin{equation}
    \mathcal{L}_i(t) = \frac{1}{2}{\bm{\epsilon}^{[i]}}^{T} \bm{\epsilon}^{[i]}
    \label{eqn_Li_Energy_Local}
\end{equation}
Differentiating along the trajectories of~\eqref{eqn_ThetaUpdate_Local}, and using $\dot{\mathbf{y}}^{[i]}=\textbf{J}_\uptheta^{[i]}\dot{\bm{\uptheta}}^{[i]}$ together with the definition~\eqref{eqn_ErrFunc_Local}, gives
\begin{equation}
  \dot{\mathcal{L}}_i= - \lambda_i {\bm{\epsilon}^{[i]}}^{T} \textbf{J}_\uptheta^{[i]} \bm{\epsilon}^{[i]}
  \label{eqn_Li_dot_Local}
\end{equation}
The sign of~\eqref{eqn_Li_dot_Local} is controlled entirely by the local parameter Jacobian $\textbf{J}_\uptheta^{[i]}$. If that Jacobian is strictly positive definite, then $\dot{\mathcal{L}}_i<0$ whenever $\bm{\epsilon}^{[i]}\neq\mathbf{0}$, and the local subsystem is asymptotically stable by the Lyapunov criterion and Barbalat's lemma \cite{nguyen2018lyapunov,barkana2014invariance,farkas2016variations}.

Positive-definiteness of $\textbf{J}_\uptheta^{[i]}$ is not an extra assumption. From the layer architecture~\eqref{eqn_DLArch},
\[
  \textbf{J}_\uptheta^{[i]} = \frac{\partial g_i}{\partial \mathbf{z}^{[i]}} \frac{\partial \mathbf{z}^{[i]}}{\partial \bm{\uptheta}^{[i]}}
\]
and the second factor is the incoming activation, which is generically full rank. The first factor is the diagonal matrix of activation slopes $g_i'$. Under Assumption~\ref{asm_mono} those slopes are strictly positive and bounded away from zero, so $\textbf{J}_\uptheta^{[i]}$ is strictly positive definite on the operating domain.

\begin{proposition}[Independent local Lyapunov decay]
\label{prop_local_lyapunov}
Under Assumption~\ref{asm_mono}, the local Jacobian $\textbf{J}_\uptheta^{[i]}$ is strictly positive definite, the energy~\eqref{eqn_Li_Energy_Local} satisfies $\dot{\mathcal{L}}_i\le 0$ with equality if and only if $\bm{\epsilon}^{[i]}=\mathbf{0}$, and the local learning subsystem of layer $i$ is asymptotically stable.
\end{proposition}

In this regime a parametric leakage on $\bm{\uptheta}^{[i]}$ is not essential for stability. Leakage remains available as a design choice --- it can still encode a Bayesian prior, as in Section~\ref{sec:vfe} --- but it is no longer required by the local energy balance.

\subsection{Collapse of the local manifold}
\label{sec:local_manifold}

The same local Jacobian that makes $\dot{\mathcal{L}}_i$ negative also collapses the parameter constraint. Linearising the local mismatch about the ideal parameter of layer $i$ produces the Lie tangent relation
\begin{equation}
  \bm{\epsilon}^{[i]} + \textbf{J}_\uptheta^{[i]} \delta\bm{\uptheta}^{[i]} = \mathbf{0}
  \label{eqn_Manifold_Local}
\end{equation}
Because $\textbf{J}_\uptheta^{[i]}$ is strictly positive definite,~\eqref{eqn_Manifold_Local} has the unique solution $\delta\bm{\uptheta}^{[i]}=\mathbf{0}$ once $\bm{\epsilon}^{[i]}=\mathbf{0}$. Thus the local error vanishing implies the local parameter error vanishing, autonomously.

\begin{proposition}[Collapse of the local manifold]
\label{prop_local_manifold}
Under the conditions of Proposition~\ref{prop_local_lyapunov}, the local constraint~\eqref{eqn_Manifold_Local} is a local diffeomorphism. Consequently $\bm{\epsilon}^{[i]}\to\mathbf{0}$ implies $\delta\bm{\uptheta}^{[i]}\to\mathbf{0}$.
\end{proposition}

Taken together, Propositions~\ref{prop_local_decoupling}--\ref{prop_local_manifold} are the mathematical content of the claim that a highly complex online learner is isomorphic to a family of independent local learners. The remainder of the paper is devoted to realising the latent targets $\mathbf{y}_*^{[i]}$ by a computable architecture, and to lifting the local Lyapunov argument to a statement about the hierarchy as a whole.

% =========================================================
% Predictive Coding as a Realisation of Local Targets
% =========================================================
\section{Predictive Coding as a Realisation of Local Targets}
\label{sec:pc}

The local law of Section~\ref{sec:local} is complete as a stability statement, but incomplete as an architecture: it assumes that the latent targets $\mathbf{y}_*^{[i]}$ are given. The extended prediction--reconstruction pair of Fig.~\ref{fig:OAL_frameworks}d, arranged in the dual form~\eqref{eqn_PR_DualFramework}, identifies where those targets enter the system: they are the layer-wise counterparts supplied by the recognition or generative branch $\mathcal{R}$ and compared with the predictive branch $\mathcal{P}$. This section replaces the assumed targets by a computable backward map, which is the engineering form of predictive coding.

\subsection{From a hypothetical reference network to a backward generative map}
\label{sec:pc_arch}

The architecture of Fig.~\ref{fig:IsomorphismOAL}c exhibits the stability properties established in Propositions~\ref{prop_local_decoupling}--\ref{prop_local_manifold} because its error is local. The configuration remains theoretical so long as $\mathbf{y}_*^{[i]}$ is supplied by an omniscient reference network. Fig.~\ref{fig:IsomorphismOAL}d introduces a variant that is practically implementable and dynamically equivalent. The local reference of layer $i$ is now propagated backward from the reference of layer $i+1$,
\begin{equation}
 \mathbf{y}_*^{[i]} = f_{\mathbb{NN}, i+1}^*(\mathbf{y}_*^{[i+1]}, \bm{\Phi}^{[i+1]})
 \label{eqn_RefFunc_Local}
\end{equation}
where the backward parameter matrix is the transpose of the forward one,
\begin{equation}
  \bm{\Phi}^{[i+1]} = {\bm{\uptheta}^{[i+1]}}^T
  \label{eqn_ForBwd_Para}
\end{equation}
This is precisely the architecture of predictive coding \cite{friston2009theory,Gabhart2025PC,Hosoya2005PC,Huang2011PC,Ndri2025PC,rao1999predictive}, which is widely hypothesised to be a foundational principle of learning in biological intelligence. The local mismatch~\eqref{eqn_ErrFunc_Local} is now a computable residual between a bottom-up prediction and a top-down target, and the local law~\eqref{eqn_ThetaUpdate_Local} remains unchanged. In particular, learning stability of the hierarchy is still guaranteed by the localised nature of the adaptation, provided that all activation functions are strictly monotonic (Assumption~\ref{asm_mono}).

\begin{figure}[!b]
	\begin{center}\footnotesize
		{\begin{tabular}{l}
          {\includegraphics[scale=0.5]{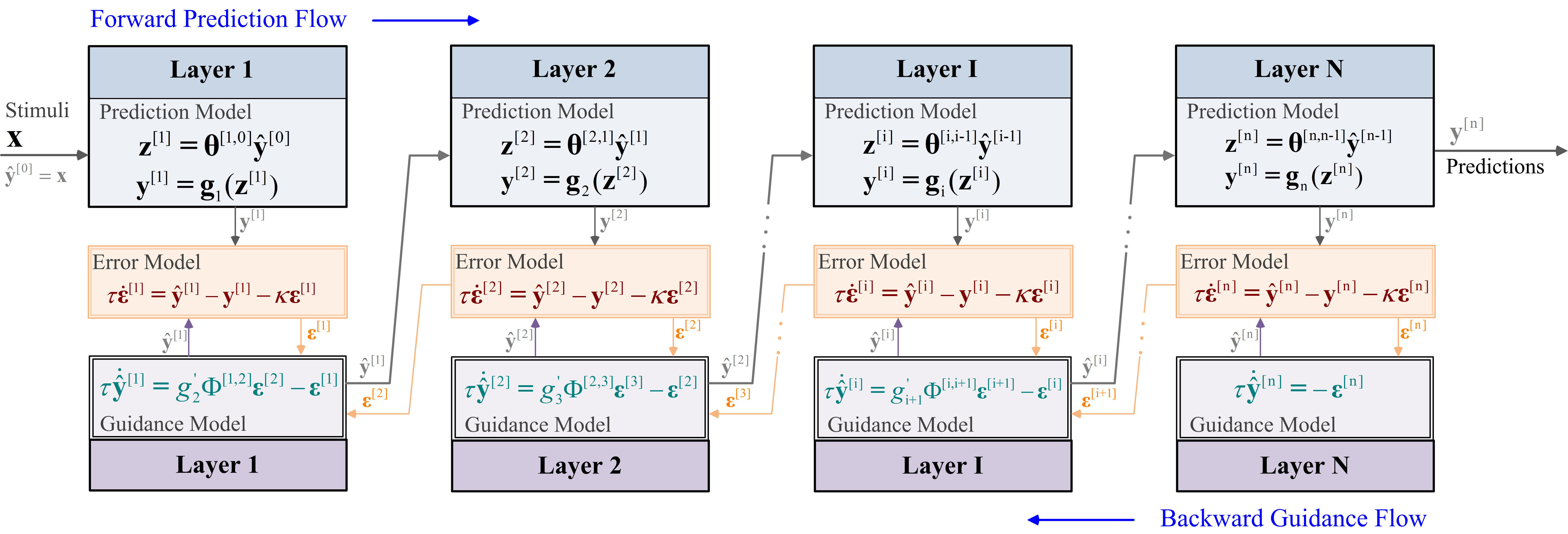}} \\ \addlinespace[1.5ex]
		  a) Predictive coding structured guidance flow \\ \addlinespace[3ex]
          {\includegraphics[scale=0.5]{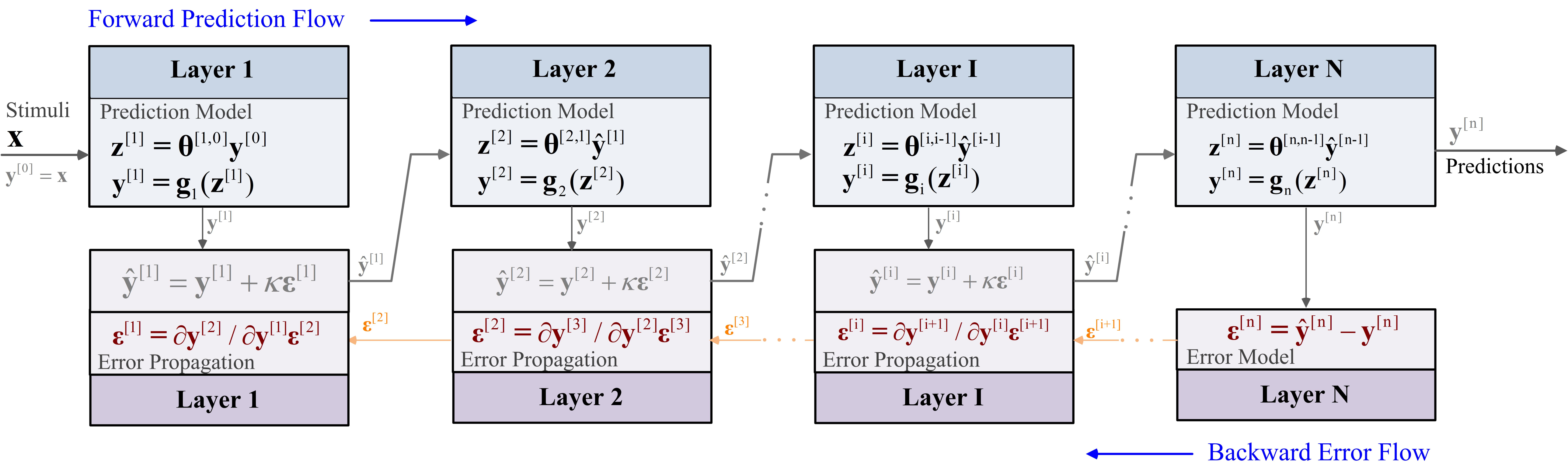}} \\ \addlinespace[1.5ex]
		  b) Predictive coding structured quasi-steady-state error flow \\ \addlinespace[3ex]
         {\includegraphics[scale=0.5]{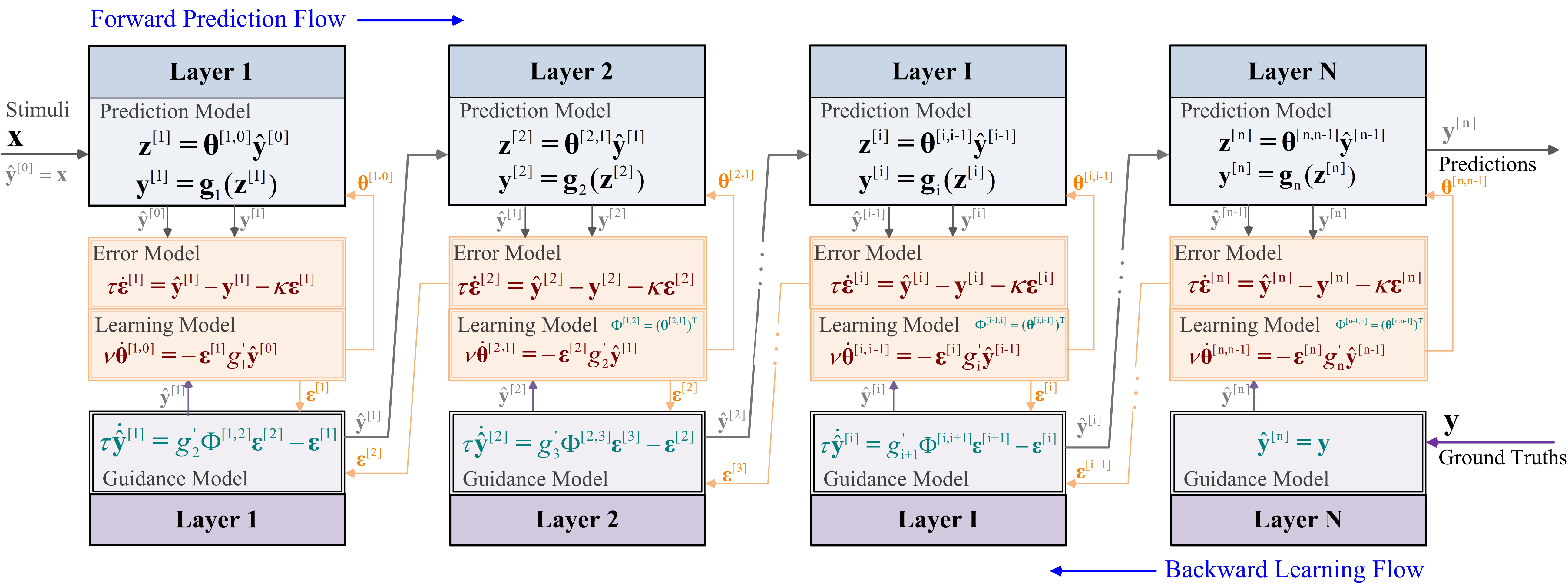}} \\ \addlinespace[1.5ex]
		  c) Predictive coding structured learning flow
		\end{tabular}}
	\end{center}
\vspace{0.5em}
\caption{Predictive coding (guidance backpropagation) architectures. The backward path carries a precision-weighted residual that is added to the forward representation of each layer. Panel (a) is the full dynamical flow; panel (b) is the quasi-steady-state reduction in which the fast representation has already equilibrated; panel (c) is the resulting local learning law.}
\label{Fig:PrdvCd}
\end{figure}

\begin{figure}[!b]
	\begin{center}\footnotesize
		{\begin{tabular}{l}
          {\includegraphics[scale=0.5]{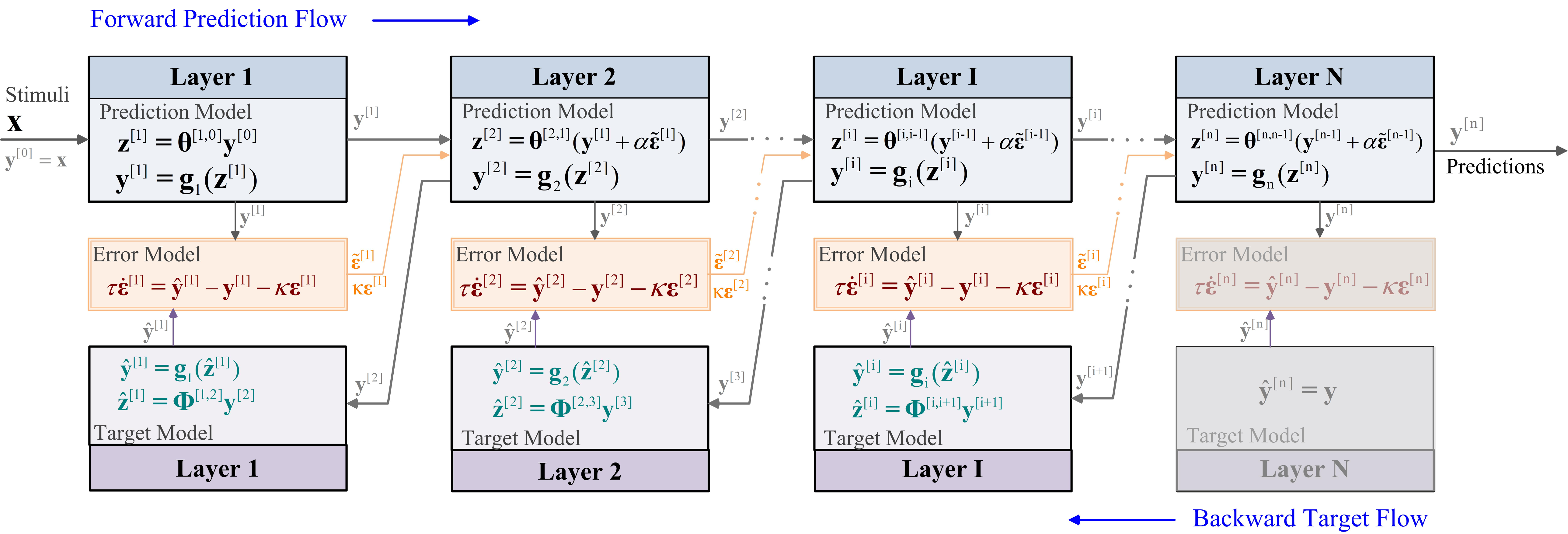}} \\ \addlinespace[1.5ex]
		  a) Predictive coding structured transit target flow \\ \addlinespace[3ex]
          {\includegraphics[scale=0.5]{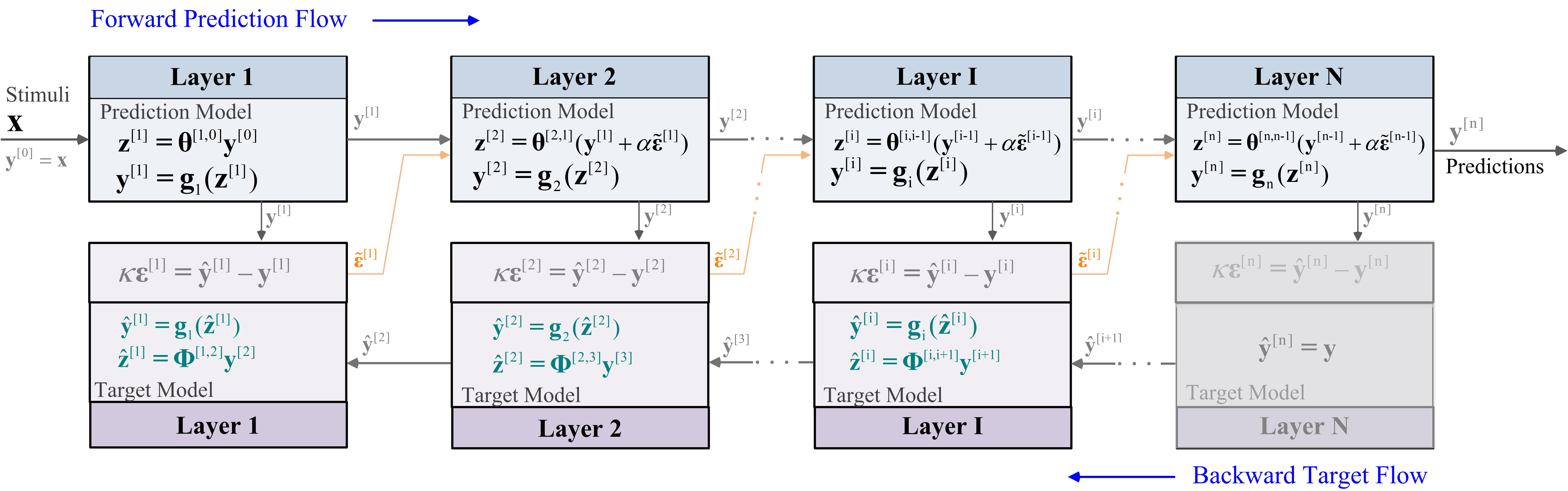}} \\ \addlinespace[1.5ex]
		  b) Predictive coding structured quasi-steady-state target flow \\ \addlinespace[3ex]
         {\includegraphics[scale=0.5]{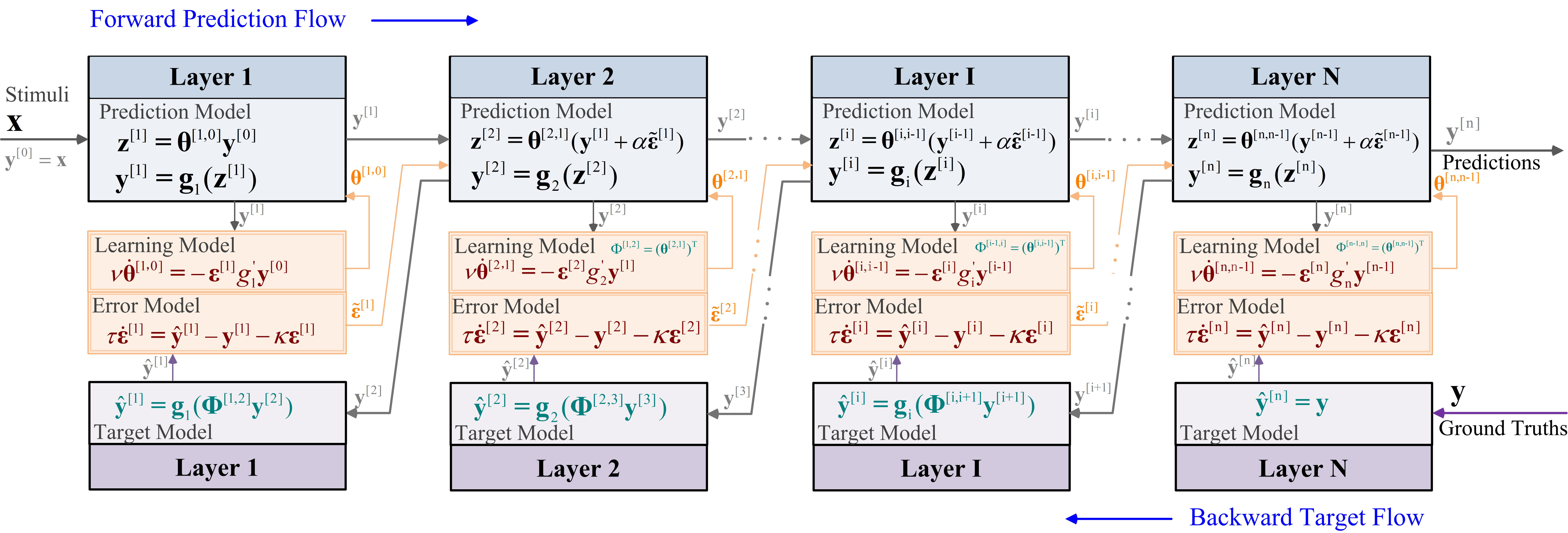}} \\ \addlinespace[1.5ex]
		  c) Predictive coding structured learning flow
		\end{tabular}}
	\end{center}
\vspace{0.5em}
\caption{Predictive coding (target backpropagation) architectures. The backward path carries the latent target itself, and the residual is formed locally at each layer. The three panels correspond to those of Fig.~\ref{Fig:PrdvCd}.}
\label{Fig:PrdvTgt}
\end{figure}

Two concrete realisations of~\eqref{eqn_RefFunc_Local} are shown in Figs.~\ref{Fig:PrdvCd} and~\ref{Fig:PrdvTgt}. Fig.~\ref{Fig:PrdvCd} is a reconstruction-based, or guidance-flow, architecture: the backward path carries a precision-weighted error that is added to the forward representation. Fig.~\ref{Fig:PrdvTgt} is a generative, or target-flow, architecture: the backward path carries the target itself, and the residual is formed locally. The two realisations are dynamically equivalent under~\eqref{eqn_ForBwd_Para}, and both operate by a strict mathematical isomorphism between hierarchical variational inference and nonlinear dynamics. The remainder of this section writes that isomorphism in engineering form.

An implicit requirement, already stated as Assumption~\ref{asm_stream}, is that the incoming sensory stream be continuous in time, hence differentiable. This contrasts sharply with the discrete sampling from labelled datasets that characterises offline training, which is generally non-differentiable. Although the localised active-learning framework inherent to predictive coding has been investigated largely as a model of biological intelligence, the present work translates the same architecture into an engineering statement, with the explicit structural implementations of Figs.~\ref{Fig:PrdvCd} and~\ref{Fig:PrdvTgt}.

\subsection{Layer dynamics and variational inversion}
\label{sec:pc_math}

Unlike conventional architectures that rigidly depend on a global backward pass, predictive-coding-style learning is a decentralised framework in which local layers operate entirely in parallel. A key benefit of this structural decoupling is that the global free energy scales as a linear combination of the free energies of the local layers, which is the lifting argument of Section~\ref{sec:vfe}. Modelling the unobserved environmental state as $\hat{\mathbf{x}}$, which enters the hierarchy at the sensory boundary as $\mathbf{x}$ (equivalently $\mathbf{y}^{[0]}$), the stochastic dynamics at a representative layer $i$ are
\begin{equation}
  d\hat{\mathbf{Y}}^{[i]} = g_i(\mathbf{\Phi}^{[i+1]} \mathbf{y}^{[i+1]})dt + (\boldsymbol{\Sigma}^{[i]})^{1/2}d\mathbf{W}_t^{[i]}
  \label{eqn_PC_LayerDyn}
\end{equation}
Here $g_i$ is the layer-specific nonlinear transformation parameterised by the backward structural matrix $\mathbf{\Phi}^{[i+1]}$, which shares its value with the forward parameter $\bm{\uptheta}^{[i+1]}$ by~\eqref{eqn_ForBwd_Para}. The diffusion term $(\boldsymbol{\Sigma}^{[i]})^{1/2}$ models the Gaussian noise acting on the target generative model. Because the Brownian increment $d\mathbf{W}_t^{[i]}$ is nowhere differentiable, ordinary calculus is replaced by It\^{o}'s lemma \cite{ito1951SDE}, which accounts for the quadratic variation through the identity $(d\mathbf{W}_t^{[i]})^2 = \mathbf{I}\, dt$.

The internal generative model $p(\hat{\mathbf{Y}}^{[i]})$, which governs the top-down backward target flow of Fig.~\ref{Fig:PrdvTgt}, continuously tracks the joint probability density over these hierarchical target trajectories. To bypass prohibitive sampling, layer $i$ establishes an active recognition density $q(\mathbf{Y}^{[i]} \mid \bm{\uptheta}^{[i]})$ that approximates the representations driven by the bottom-up forward prediction flow. Real-time inference minimises the Kullback--Leibler divergence between this forward variational proxy and the posterior generated by the downward target stream,
\begin{equation}
  \mathbf{y}_*^{[i]} = \arg\min_{\mathbf{y}^{[i]}} D_{\text{KL}}
    \big[q(\mathbf{Y}^{[i]} \mid \mathbf{y}^{[0:i-1]},\bm{\uptheta}^{[i]}) \parallel p(\hat{\mathbf{Y}}^{[i]} \mid \mathbf{y}^{[i+1:n]}, \mathbf{\Phi}^{[i+1]})\big]
  \label{eqn_PC_Map}
\end{equation}
Here $\mathbf{Y}^{[i]}$ and $\hat{\mathbf{Y}}^{[i]}$ are the random variables, whereas $\mathbf{y}^{[i]}$ and $\hat{\mathbf{y}}^{[i]}$ designate their realised expectations. Under the Laplace approximation,~\eqref{eqn_PC_Map} is equivalent to finding the $\mathbf{y}_*^{[i]}$ that suppresses the instantaneous prediction error against the top-down conditional generative mean, where $\mathbb{E}[q(\mathbf{Y}^{[i]} \mid \mathbf{y}^{[i-1]}, \bm{\uptheta}^{[i]})] = \hat{\mathbf{y}}^{[i]}$. This variational inversion occurs dynamically at every layer $i$ and instant $t$, which is what enables immediate self-correction under domain shift.

\subsection{The generation--prediction--evaluation--correction loop}
\label{sec:pc_loop}

The core of the local \textbf{OAL} framework is a tightly coupled, four-phase variational update cycle executed continuously at runtime. Rather than optimising over distinct batches, the system balances forward inference with backward generation through an integrated sequence of operations at the representative layer $i$, as outlined in Fig.~\ref{Fig:PrdvTgt}.

\noindent \textbf{Generation.} The system invokes its internal generative model along the top-down backward target flow. Evaluating the expectation under the generative density yields the target
\begin{equation}
  \hat{\mathbf{y}}^{[i]} = \mathbb{E}_{p}\big[\mathbf{g}_i(\mathbf{\Phi}^{[i+1]} \mathbf{y}^{[i+1]})\big] = \int_{\mathcal{Y}} \mathbf{g}_i(\mathbf{\Phi}^{[i+1]} \mathbf{y}^{[i+1]}) \cdot p(\hat{\mathbf{Y}}^{[i]} \mid \mathbf{y}^{[i+1:n]}, \mathbf{\Phi}^{[i+1]}) \,d\hat{\mathbf{Y}}^{[i]}
  \label{eqn_PC_Generation}
\end{equation}

\noindent \textbf{Prediction.} The system projects its active variational recognition density along the bottom-up forward prediction flow. Evaluating this expectation yields the layer representation
\begin{equation}
  \mathbf{y}^{[i]} = \mathbb{E}_{q}\big[\mathbf{Y}^{[i]}\big] = \int_{\mathcal{Y}} \mathbf{Y}^{[i]} \cdot q(\mathbf{Y}^{[i]} \mid \mathbf{y}^{[0:i-1]}, \bm{\uptheta}^{[i]}) \,d\mathbf{Y}^{[i]}
  \label{eqn_PC_Prediction}
\end{equation}

\noindent \textbf{Evaluation.} Upon encountering the top-down target, the layer evaluates its local tracking mismatch by computing a precision-weighted instantaneous prediction error,
\begin{equation}
  \boldsymbol{\epsilon}^{[i]} = (\boldsymbol{\Pi}^{[i]})^{1/2} (\mathbf{y}^{[i]} - \hat{\mathbf{y}}^{[i]})
  \label{eqn_PC_Eval}
\end{equation}
Here $\boldsymbol{\Pi}^{[i]} = (\boldsymbol{\Sigma}^{[i]})^{-1}$ is the localised precision matrix of layer $i$, which weights the tracking error inversely against channel noise. Equation~\eqref{eqn_PC_Eval} is the precision-weighted form of~\eqref{eqn_ErrFunc_Local}; the two coincide when $\boldsymbol{\Pi}^{[i]}=\mathbf{I}$.

\noindent \textbf{Correction.} These precision-weighted error fields drive the continuous-time optimisation of the system. The joint trajectories of the layer representations and the structural parameters are updated by localised gradients of the prediction error,
\begin{gather}
  d\mathbf{y}^{[i]} = -\kappa \cdot \nabla_{\mathbf{y}^{[i]}} \boldsymbol{\epsilon}^{[i]} \,dt \label{eqn_PC_yUpdate} \\
  d\bm{\uptheta}^{[i]} = -\boldsymbol{\Gamma} \cdot \nabla_{\bm{\uptheta}^{[i]}} \boldsymbol{\epsilon}^{[i]} \,dt
  \label{eqn_PC_thetaUpdate}
\end{gather}
where $\kappa > 0$ is the scalar representation-inference rate and $\boldsymbol{\Gamma} = \boldsymbol{\Gamma}^T > 0$ is the positive-definite parameter-learning-rate matrix. Equation~\eqref{eqn_PC_thetaUpdate} is the stochastic-differential form of the local law~\eqref{eqn_ThetaUpdate_Local}; the two coincide in the noise-free, precision-unity limit.

The four-phase cycle is the entire online algorithm. There is no separate training phase, no labelled target, and no global backward pass. What remains is to identify the energy of which~\eqref{eqn_PC_yUpdate}--\eqref{eqn_PC_thetaUpdate} are the gradients, and to prove that the sum of those energies is a Lyapunov function for the hierarchy. That is the content of Section~\ref{sec:vfe}.

% =========================================================
% Variational Free Energy and Hierarchical Stability
% =========================================================
\section{Variational Free Energy and Hierarchical Stability}
\label{sec:vfe}

The four-phase cycle of Section~\ref{sec:pc} is a pair of gradient flows. This section identifies the energy of which they are the gradients, shows that the global energy is exactly the sum of the local ones, and lifts Propositions~\ref{prop_local_decoupling}--\ref{prop_local_manifold} to a statement about the hierarchy as a whole.

\subsection{Isomorphism of the layered free energy}
\label{sec:vfe_iso}

The structural centrepiece of the local framework is an isomorphism that maps variational free energy onto a dual-loop, hierarchically layered network, forcing both sub-systems to independently optimise an identical local energy landscape. Within the decentralised framework, layer $i$ evaluates the negative log-likelihood of local representations, which characterises the layer-specific noise surprise
\[
  -\ln p\big(\hat{\mathbf{Y}}^{[i]} \mid \mathbf{y}^{[i+1:n]}, \mathbf{\Phi}^{[i+1]}\big)
\]
Evaluating the true marginal density over the entire latent space is intractable, so a localised active recognition density $q(\mathbf{Y}^{[i]} \mid \mathbf{y}^{[0:i-1]}, \bm{\uptheta}^{[i]})$ is introduced as a variational proxy. The identity
\[
\begin{array}{rcl}
  -\ln p\big(\hat{\mathbf{Y}}^{[i]} \mid \mathbf{y}^{[i+1:n]}, \mathbf{\Phi}^{[i+1]}\big)
  &=&  -\ln \displaystyle\int_{\mathcal{Y}} p\big(\mathbf{Y}^{[i]},\hat{\mathbf{Y}}^{[i]} \mid \mathbf{y}^{[i+1:n]}, \mathbf{\Phi}^{[i+1]}\big) \,d\mathbf{Y}^{[i]}\\
   &=& -\ln \displaystyle\int_{\mathcal{Y}} q(\mathbf{Y}^{[i]} \mid \mathbf{y}^{[0:i-1]}, \bm{\uptheta}^{[i]})
    \dfrac{p\big(\mathbf{Y}^{[i]},\hat{\mathbf{Y}}^{[i]} \mid \mathbf{y}^{[i+1:n]}, \mathbf{\Phi}^{[i+1]}\big)}{q(\mathbf{Y}^{[i]} \mid \mathbf{y}^{[0:i-1]}, \bm{\uptheta}^{[i]})} \,d\mathbf{Y}^{[i]}
\end{array}
\]
together with Jensen's inequality $\mathbb{E}[\ln X]\le \ln\mathbb{E}[X]$, yields the upper bound
\[
  -\ln p(\hat{\mathbf{Y}}^{[i]} \mid \mathbf{y}^{[i+1:n]}, \mathbf{\Phi}^{[i+1]}) \leq \int_{\mathcal{Y}} q(\mathbf{Y}^{[i]} \mid \mathbf{y}^{[0:i-1]}, \bm{\uptheta}^{[i]}) \ln \left( \frac{q(\mathbf{Y}^{[i]} \mid \mathbf{y}^{[0:i-1]}, \bm{\uptheta}^{[i]})}{p(\mathbf{Y}^{[i]}, \hat{\mathbf{Y}}^{[i]} \mid \mathbf{y}^{[i+1:n]}, \mathbf{\Phi}^{[i+1]})} \right) d\mathbf{Y}^{[i]}
\]
The right-hand side is the localised variational free energy $\mathcal{L}_i$. Tracing the decentralised routing of Fig.~\ref{Fig:PrdvTgt}, the latent $\mathbf{Y}^{[i]}$ is driven along the forward path and $\hat{\mathbf{Y}}^{[i]}$ along the backward path, and the two conditional loops factorise as
\[
  p\big(\mathbf{Y}^{[i]}, \hat{\mathbf{Y}}^{[i]} \mid \mathbf{y}^{[i+1:n]}, \mathbf{\Phi}^{[i+1]}\big) = p\big(\mathbf{Y}^{[i]} \mid \mathbf{y}^{[i-1]}, \bm{\uptheta}_0^{[i]}\big)\; p\big(\hat{\mathbf{Y}}^{[i]} \mid \mathbf{y}^{[i+1:n]}, \mathbf{\Phi}^{[i+1]}\big)
\]
Substituting this factorisation decomposes $\mathcal{L}_i$ into a complexity term that regularises against a structural prior and an accuracy term that matches the generative model,
\begin{equation}
  \mathcal{L}_i(\mathbf{y}^{[i]}, \bm{\uptheta}^{[i]}) = \underbrace{D_{\text{KL}}\big[q(\mathbf{Y}^{[i]} \mid \mathbf{y}^{[0:i-1]}, \bm{\uptheta}^{[i]}) \parallel p(\mathbf{Y}^{[i]} \mid \mathbf{y}^{[i-1]}, \bm{\uptheta}_0^{[i]})\big]}_{\text{Complexity (structural prior guard)}}
  - \underbrace{\mathbb{E}_{q}\big[\ln p(\hat{\mathbf{Y}}^{[i]} \mid \mathbf{y}^{[i+1:n]}, \mathbf{\Phi}^{[i+1]})\big]}_{\text{Accuracy (model matching)}}
  \label{eqn_PC_FreeEnergy}
\end{equation}
This is a localised instantiation of the variational free energy of Friston \cite{friston2010Brain}. The density $p(\mathbf{Y}^{[i]} \mid \mathbf{y}^{[i-1]}, \bm{\uptheta}_0^{[i]})$ is the prior, and $q(\mathbf{Y}^{[i]} \mid \mathbf{y}^{[0:i-1]}, \bm{\uptheta}^{[i]})$ is the real-time recognition density. Under the Laplace approximation, $q(\mathbf{Y}^{[i]})\sim\mathcal{N}(\mathbf{y}^{[i]}, \boldsymbol{\Sigma}^{[i]})$ with precision $\boldsymbol{\Pi}^{[i]}=(\boldsymbol{\Sigma}^{[i]})^{-1}$, the functional collapses to a tracking-centric quadratic that serves as the shared objective across the hierarchy,
\begin{equation}
  \mathcal{L}_i(\mathbf{y}^{[i]}, \bm{\uptheta}^{[i]}) =
   \frac{1}{2} \big\|\bm{\uptheta}_0^{[i]} - \bm{\uptheta}^{[i]}\big\|_F^2 +
  \frac{1}{2}\big(\mathbf{y}^{[i]} - \hat{\mathbf{y}}^{[i]}\big)^T \boldsymbol{\Pi}^{[i]} \big(\mathbf{y}^{[i]} - \hat{\mathbf{y}}^{[i]}\big)
  \label{eqn_PC_VFE}
\end{equation}
The Frobenius penalty anchors the real-time parameter to a pre-trained configuration $\bm{\uptheta}_0^{[i]}$; it is a Bayesian regulariser, not a stability requirement, which is consistent with Proposition~\ref{prop_local_lyapunov}. With~\eqref{eqn_PC_FreeEnergy} in hand, the correction laws~\eqref{eqn_PC_yUpdate} and~\eqref{eqn_PC_thetaUpdate} are the gradients of the same energy,
\begin{gather}
  d\mathbf{y}^{[i]} = -\kappa \cdot \nabla_{\mathbf{y}^{[i]}} \mathcal{L}_i(\mathbf{y}^{[i]}, \bm{\uptheta}^{[i]}) \,dt \label{eqn_PC_yGrad} \\
  d\bm{\uptheta}^{[i]} = -\boldsymbol{\Gamma} \cdot \nabla_{\bm{\uptheta}^{[i]}} \mathcal{L}_i(\mathbf{y}^{[i]}, \bm{\uptheta}^{[i]}) \,dt
  \label{eqn_PC_thetaGrad}
\end{gather}

The decentralised topology splits this objective across two timescale-separated channels.

\noindent \textbf{Local inference layer.} A fast, high-frequency channel at timescale $\tau$, modulating the representation $\mathbf{y}^{[i]}$ so as to track the incoming target manifold without altering the structural weights.

\noindent \textbf{Local learning layer.} A slow, macro-timescale channel at $T\gg\tau$, aggregating systematic, unmodelled prediction errors over extended windows to update $\bm{\uptheta}^{[i]}$.

Because both channels descend the exact same energy $\mathcal{L}_i$, they remain strictly isomorphic. Instantaneous local representation corrections therefore complement, rather than conflict with, long-term structural updates. This is the dual-loop structure that Section~\ref{sec:forgetting} will exploit for the protection of parametric priors.

\subsection{A Lyapunov function for the hierarchy}
\label{sec:proof}

The architectural isomorphism across the hierarchy makes a formal proof of global asymptotic stability possible. Without this structural link, independent parameter and representation updates across different layers could diverge under highly nonlinear environmental perturbations. The global variational energy is the linear combination of the localised free energies,
\begin{equation}
  \mathcal{L}(\mathbb{Y}, \bm{\Theta}) = \sum_{i=1}^{n} \mathcal{L}_i(\mathbf{y}^{[i]}, \bm{\uptheta}^{[i]})
  \label{eqn_PC_GlobalEnergy}
\end{equation}
Let $\bm{\uptheta}_*^{[i]}$ denote the ideal parameter of the shifted domain at layer $i$, and let $\delta\bm{\uptheta}_t^{[i]} = \bm{\uptheta}_*^{[i]} - \bm{\uptheta}_t^{[i]}$ be the corresponding error matrix. A global, radially unbounded candidate Lyapunov function on the joint representation space $\mathbb{Y}=\{\mathbf{y}^{[1]},\dots,\mathbf{y}^{[n]}\}$ and parameter space $\bm{\Theta}=\{\bm{\uptheta}^{[1]},\dots,\bm{\uptheta}^{[n]}\}$ is
\begin{equation}
  V(\mathbb{Y}, \bm{\Theta}) = \mathcal{L}(\mathbb{Y}, \bm{\Theta}) +
  \frac{1}{2} \sum_{i=1}^{n} \underbrace{\text{Tr}\big[(\delta\bm{\uptheta}_t^{[i]})^T \boldsymbol{\Gamma}^{-1} \delta\bm{\uptheta}_t^{[i]}\big]}_{\text{Parameter error metric}\;\Lambda^{[i]}} +
  \frac{1}{2}  \sum_{i=1}^{n} \underbrace{\text{Tr}\big[(\Delta\bm{\uptheta}_t^{[i]})^T \gamma \Delta\bm{\uptheta}_t^{[i]}\big]}_{\text{Parameter regularisation} \; \Omega^{[i]}}
  \label{eqn_PC_LypFun}
\end{equation}
The first trace is the instantaneous distance in the structural parameter-error space, scaled inversely by the learning rate $\boldsymbol{\Gamma}^{-1}$; it bridges the representation and weight update dynamics. The second trace is the parameter regularisation anchored to the pre-trained domain prior at each layer,
\begin{equation*}
  \Omega^{[i]}(\bm{\uptheta}_t^{[i]}, \bm{\uptheta}_0^{[i]})
  = \frac{1}{2} \gamma \text{Tr}\big[(\bm{\uptheta}_0^{[i]} - \bm{\uptheta}_t^{[i]})^T (\bm{\uptheta}_0^{[i]} - \bm{\uptheta}_t^{[i]})\big]
  = \frac{1}{2} \gamma \text{Tr}\big[ (\Delta\bm{\uptheta}_t^{[i]})^T \Delta\bm{\uptheta}_t^{[i]}\big]
\end{equation*}
Evaluating the total time derivative $\dot{V}$ along the interconnected trajectories yields
\begin{equation}
  \dot{V} = \sum_{i=1}^{n} \left[ \left(\frac{\partial \mathcal{L}}{\partial \mathbf{y}^{[i]}}\right)^T \dot{\mathbf{y}}^{[i]} + \text{Tr}\left[\left(\frac{\partial \mathcal{L}}{\partial \bm{\uptheta}^{[i]}}\right)^T \dot{\bm{\uptheta}}^{[i]}\right] + \text{Tr}\big[(\delta\bm{\uptheta}_t^{[i]})^T \boldsymbol{\Gamma}^{-1} \dot{\delta\bm{\uptheta}}_t^{[i]}\big] +
  \text{Tr}\left[(\Delta\bm{\uptheta}_t^{[i]})^T \gamma \Delta\dot{\bm{\uptheta}}_t^{[i]}\right] \right]
  \label{eqn_PC_LypDFun}
\end{equation}
Both $\bm{\uptheta}_*^{[i]}$ and $\bm{\uptheta}_0^{[i]}$ are invariant, so $\delta\dot{\bm{\uptheta}}_t^{[i]} = \Delta\dot{\bm{\uptheta}}_t^{[i]} = -\dot{\bm{\uptheta}}_t^{[i]}$. Substituting the learning laws~\eqref{eqn_PC_yGrad} and~\eqref{eqn_PC_thetaGrad}, which are the localised gradients $\dot{\mathbf{y}}^{[i]} = -\kappa \nabla_{\mathbf{y}^{[i]}} \mathcal{L}_i$ and $\dot{\bm{\uptheta}}^{[i]} = -\boldsymbol{\Gamma} \nabla_{\bm{\uptheta}^{[i]}} \mathcal{L}_i$, gives
\begin{equation*}
  \dot{V} =\sum_{i=1}^{n} \left[-\kappa \left\| \frac{\partial \mathcal{L}_i}{\partial \mathbf{y}^{[i]}} \right\|^2 - \text{Tr}\left[\left({\frac{\partial \mathcal{L}_i}{\partial \bm{\uptheta}^{[i]}}}\right)^T \boldsymbol{\Gamma} \frac{\partial \mathcal{L}_i}{\partial \bm{\uptheta}^{[i]}}\right] +
  \text{Tr}\left[\left(\delta\bm{\uptheta}_t^{[i]}\right)^T \frac{\partial \mathcal{L}_i}{\partial \bm{\uptheta}^{[i]}}\right] +
  \gamma \text{Tr}\left[\left(\Delta\bm{\uptheta}_t^{[i]}\right)^T \boldsymbol{\Gamma} \frac{\partial \mathcal{L}_i}{\partial \bm{\uptheta}^{[i]}} \right] \right]
\end{equation*}
A first-order Taylor expansion of the localised parameter gradient about the ideal target $\bm{\uptheta}_*^{[i]}$ yields
\begin{equation*}
  \frac{\partial \mathcal{L}_i}{\partial \bm{\uptheta}^{[i]}} = -\boldsymbol{\mathcal{H}}_{\theta}^{[i]} \delta\bm{\uptheta}_t^{[i]} + \boldsymbol{\mathcal{O}}(\|\delta\bm{\uptheta}_t^{[i]}\|_F^2)
\end{equation*}
where $\boldsymbol{\mathcal{H}}_{\theta}^{[i]} = \nabla_{\bm{\uptheta}^{[i]}}^2 \mathcal{L}_i$ is the localised parameter Hessian. Under the quadratic convexity of~\eqref{eqn_PC_VFE} with respect to $\bm{\uptheta}^{[i]}$, this Hessian is positive definite, $\boldsymbol{\mathcal{H}}_{\theta}^{[i]}>0$, and the negative sign originates from $\delta\bm{\uptheta}_t^{[i]} = \bm{\uptheta}_*^{[i]} - \bm{\uptheta}_t^{[i]}$. For the purpose of the expansion one may take $\delta\bm{\uptheta}_t^{[i]} \approx \Delta\bm{\uptheta}_t^{[i]}$. Substituting back isolates the core tracking matrix of each layer,
\begin{equation}
  \dot{V} = \sum_{i=1}^{n} \left[ -\kappa \left\| \frac{\partial \mathcal{L}_i}{\partial \mathbf{y}^{[i]}} \right\|^2 - \text{Tr}\left[(\delta\bm{\uptheta}_t^{[i]})^T \left[ \boldsymbol{\mathcal{H}}_{\theta}^{[i]} \boldsymbol{\Gamma} \boldsymbol{\mathcal{H}}_{\theta}^{[i]} + \boldsymbol{\mathcal{H}}_{\theta}^{[i]} + \gamma \boldsymbol{\mathcal{H}}_{\theta}^{[i]} \boldsymbol{\Gamma} \right] \delta\bm{\uptheta}_t^{[i]}\right] \right]
  \label{eqn_PC_Vdot}
\end{equation}
Because the inference rate $\kappa>0$, the learning-rate matrix is strictly positive definite ($\boldsymbol{\Gamma}=\boldsymbol{\Gamma}^T>0$), and the regularising gain satisfies $\gamma\ge 0$, the tracking operator of each layer
\begin{equation*}
  \mathbf{M}^{[i]} = \boldsymbol{\mathcal{H}}_{\theta}^{[i]} \boldsymbol{\Gamma} \boldsymbol{\mathcal{H}}_{\theta}^{[i]} + \boldsymbol{\mathcal{H}}_{\theta}^{[i]} + \gamma \boldsymbol{\mathcal{H}}_{\theta}^{[i]} \boldsymbol{\Gamma}
\end{equation*}
remains strictly positive definite ($\mathbf{M}^{[i]}>0$) across the representation manifold. (The case $\gamma=0$ is admitted: it recovers the undamped local law of Proposition~\ref{prop_local_lyapunov}, for which $\mathbf{M}^{[i]}=\boldsymbol{\mathcal{H}}_{\theta}^{[i]}\boldsymbol{\Gamma}\boldsymbol{\mathcal{H}}_{\theta}^{[i]}+\boldsymbol{\mathcal{H}}_{\theta}^{[i]}$ is still positive definite.) This structural condition guarantees that the overall Lyapunov derivative is non-positive,
\begin{equation}
  \dot{V} \leq 0 \quad \forall \, (\mathbb{Y}, \bm{\Theta})
  \label{eqn_PC_VdotSign}
\end{equation}
By LaSalle's invariance principle \cite{barkana2014invariance}, the coupled trajectories of the hierarchical system converge asymptotically to the largest invariant set where $\dot{V}=0$, which dictates
\begin{equation}
  \lim_{t \to \infty} \left\| \frac{\partial \mathcal{L}_i}{\partial \mathbf{y}^{[i]}} \right\| = 0 \quad \text{and} \quad \lim_{t \to \infty} \|\delta\bm{\uptheta}_t^{[i]}\|_F = 0
  \label{eqn_PC_Limits}
\end{equation}
for every $i\in\{1,\dots,n\}$. Both the parameter-adaptation error and the local tracking error therefore remain bounded across all layers simultaneously, and both vanish asymptotically.

\begin{theorem}[Local hierarchical stability]
\label{thm_local_stability}
Consider a deep layered network $\hat{\mathbf{y}}={f\mathbb{NN}}_\mathrm{dl}(\mathbf{x},\bm{\uptheta})$ whose layer-$i$ parameters and representations are updated by the local laws~\eqref{eqn_PC_yGrad}--\eqref{eqn_PC_thetaGrad}, equivalently~\eqref{eqn_ThetaUpdate_Local}, with local mismatch~\eqref{eqn_ErrFunc_Local} realised by the predictive-coding map~\eqref{eqn_RefFunc_Local}--\eqref{eqn_ForBwd_Para}. If every hidden-layer activation is strictly monotonic (Assumption~\ref{asm_mono}), then:
\begin{enumerate}
  \item[(i)] the local Jacobian $\textbf{J}_\uptheta^{[i]}$ is strictly positive definite, the local energy~\eqref{eqn_Li_Energy_Local} is independently non-increasing, and $\bm{\epsilon}^{[i]}\to\mathbf{0}$ implies $\delta\bm{\uptheta}^{[i]}\to\mathbf{0}$;
  \item[(ii)] the global energy~\eqref{eqn_PC_GlobalEnergy} is the sum of the local free energies~\eqref{eqn_PC_VFE}, the candidate~\eqref{eqn_PC_LypFun} is radially unbounded with $\dot{V}\le 0$, and both the local mismatch and the parameter error of every layer converge to the origin;
  \item[(iii)] neither statement depends on the network depth $n$ or on the parameter count.
\end{enumerate}
\end{theorem}

The proof of (i) is Propositions~\ref{prop_local_decoupling}--\ref{prop_local_manifold}; the proof of (ii) is the argument from~\eqref{eqn_PC_GlobalEnergy} to~\eqref{eqn_PC_Limits}; (iii) follows because the argument is written for a generic layer $i$ and lifted by the isomorphism of Fig.~\ref{fig:IsomorphismOAL}c, and because the leakage $\gamma$ enters~\eqref{eqn_PC_Vdot} only as a non-negative addend.

Two remarks delimit the theorem. First, the Laplace approximation that produces the quadratic~\eqref{eqn_PC_VFE} from the KL functional~\eqref{eqn_PC_FreeEnergy} is a local convexity statement: it is exact for Gaussian recognition densities. Second, uniqueness of $\bm{\uptheta}_*^{[i]}(t)$ is uniqueness of a slowly varying trajectory rather than of a fixed point, which is the appropriate notion for a non-stationary environment and is guaranteed by the same strict monotonicity that makes $\textbf{J}_\uptheta^{[i]}$ a local diffeomorphism.

% =========================================================
% Fisher Geometry and Catastrophic Forgetting
% =========================================================
\section{Fisher Geometry and Catastrophic Forgetting}
\label{sec:geometry}

Theorem~\ref{thm_local_stability} guarantees that a local learner converges to the origin of its parameter-error space. It does not, by itself, guarantee that the origin it finds is a global minimum of a non-convex energy, nor that the origin of a new domain can be reached without erasing the origin of an old one. Both questions are answered by reading the same local landscape~\eqref{eqn_PC_VFE} in the Fisher metric of the local recognition density.

\subsection{Local minima and the Fisher metric}
\label{sec:fisher}

Nonlinear gradient descent is highly susceptible to becoming trapped in suboptimal local minima, even though an active-learning framework typically requires global convexity of the energy that it minimises. The local \textbf{OAL} law mitigates this by forcing the updates to travel along a Riemannian statistical manifold governed by Fisher information geometry, rather than along a flat Euclidean space. For layer $i$, evaluated over the localised joint density $p(\mathbf{Y}^{[i]} \mid \mathbf{y}^{[i-1]}, \bm{\uptheta}^{[i]})$, the Riemannian metric tensor $\mathbf{G}$ is
\begin{equation}
  \mathbf{G}(\bm{\uptheta}^{[i]}) = \mathbb{E}_{p} \left[ \nabla_{\bm{\uptheta}^{[i]}} \ln p(\mathbf{Y}^{[i]} \mid \mathbf{y}^{[i-1]}, \bm{\uptheta}^{[i]}) \; \nabla_{\bm{\uptheta}^{[i]}} \ln p(\mathbf{Y}^{[i]} \mid \mathbf{y}^{[i-1]}, \bm{\uptheta}^{[i]})^T \right]
  \label{eqn_PC_Fisher}
\end{equation}
Scaling the parameter update~\eqref{eqn_PC_thetaUpdate} inversely with this metric sends the structural parameters along a localised natural-gradient trajectory \cite{amari1998FIG},
\begin{equation}
  d\bm{\uptheta}^{[i]} = -\boldsymbol{\Gamma}
  \underbrace{\mathbf{G}^{-1}(\bm{\uptheta}^{[i]})
  \nabla_{\bm{\uptheta}^{[i]}} \mathcal{L}_i(\mathbf{y}^{[i]},\bm{\uptheta}^{[i]})}
  _{\text{Natural gradient}} dt
  \label{eqn_PC_Natural}
\end{equation}
which is the Newton method of the statistical manifold.

\begin{figure}[!b]
	\centering
	\includegraphics[scale=1.3]{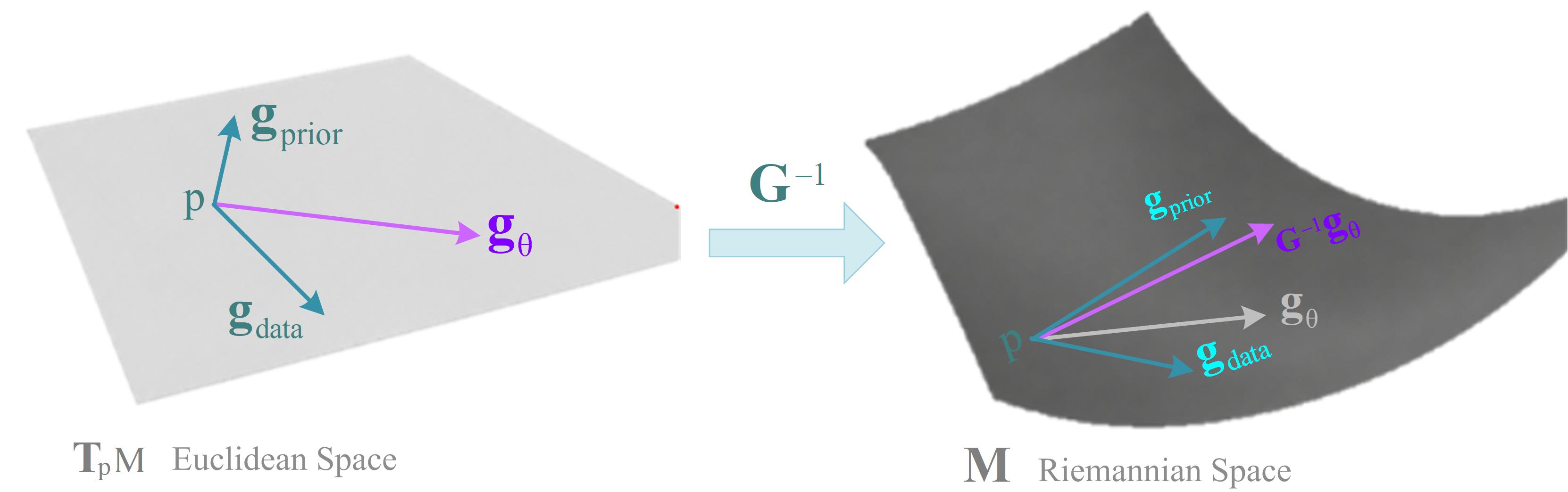}
	\caption{Geometric decoupling via the Fisher information metric. Left: in the Euclidean tangent space the data-driven gradient $\mathbf{g}_{\mathrm{data}}$ and the prior gradient $\mathbf{g}_{\mathrm{prior}}$ are not orthogonal, so an incoming update corrupts the protected prior. Right: in the inverse-Fisher metric the two gradients are informationally orthogonal, and the data component exerts zero projection onto the baseline parameters.}
	\label{fig:FisherOprt}
\end{figure}

\noindent \textbf{Metric convexification.} The inverse $\mathbf{G}^{-1}(\bm{\uptheta}^{[i]}_t)$ warps non-convex local patches of the loss. A second-order Taylor expansion relates the parameter-space Kullback--Leibler divergence to the Fisher tensor,
\begin{equation*}
  D_{\text{KL}}(\bm{\uptheta}^{[i]}_* \parallel \bm{\uptheta}^{[i]}_t) = \frac{1}{2} \text{Tr}\big[ (\delta\bm{\uptheta}_t^{[i]})^T \mathbf{G}(\bm{\uptheta}^{[i]}_*) \delta\bm{\uptheta}_t^{[i]} \big] + \boldsymbol{\mathcal{O}}(\|\delta\bm{\uptheta}_t^{[i]}\|_F^3)
\end{equation*}
When a layer encounters a local minimum at which the Euclidean gradient vanishes, $\nabla_{\bm{\uptheta}^{[i]}} \mathcal{L}_i \to \mathbf{0}$, the local loss exhibits highly uneven informational curvature. Rather than stalling, the inverse metric scales the update inversely to that curvature. Geometrically, as illustrated in Fig.~\ref{fig:FisherOprt}, this projects the flat Euclidean space onto a curved Riemannian manifold and reshapes non-convex valleys into locally well-conditioned trajectories that guide the parameter evolution past local traps toward the global minimum of~\eqref{eqn_PC_VFE}.

\begin{proposition}[Local metric convexification]
\label{prop_fisher}
Let the parameter law of layer $i$ be the natural gradient~\eqref{eqn_PC_Natural}. In a neighbourhood of any critical point of $\mathcal{L}_i$ at which $\mathbf{G}(\bm{\uptheta}^{[i]})$ is non-singular, the KL geometry induced by $\mathbf{G}$ is locally convex, and the Euclidean stall $\nabla_{\bm{\uptheta}^{[i]}}\mathcal{L}_i=\mathbf{0}$ is not an invariant set of~\eqref{eqn_PC_Natural} unless it is also a critical point of the KL divergence, i.e.\ unless $\delta\bm{\uptheta}^{[i]}=\mathbf{0}$.
\end{proposition}

The non-singularity of $\mathbf{G}$ is the statistical counterpart of the positive-definiteness of $\textbf{J}_\uptheta^{[i]}$ in Proposition~\ref{prop_local_lyapunov}: both fail if the activation slope vanishes, and both are guaranteed by Assumption~\ref{asm_mono} together with a non-degenerate local activity. The Fisher scaling is therefore not an extra architectural condition; it is the Riemannian reading of the same monotonicity that already makes the local Jacobian a diffeomorphism.

\subsection{Catastrophic forgetting and spatiotemporal isomorphism}
\label{sec:forgetting}

A standing challenge of continuous online learning is catastrophic forgetting, in which immediate adaptation to a novel domain erases previously acquired structural knowledge \cite{kirkpatrick2017overcoming,mermillod2013stability,parisi2019continual,Dohare2024Brain}. The dual-loop architecture of Section~\ref{sec:vfe_iso} eliminates this vulnerability structurally, by a spatiotemporal decoupling of inference and learning over a shared variational manifold, which casts the global parameter update as a Bayesian learning principle \cite{knill2004bayesian}.

By separating the topology into a high-frequency inference channel at a micro-timescale $\tau$ and a low-frequency learning channel at a macro-timescale $T\gg\tau$, the model prevents transient environmental fluctuations from corrupting long-term parametric memory. Instantaneous domain shifts and high-amplitude anomalies are absorbed by the fast loop through rapid latent-representation adaptation $\mathbf{y}^{[i]}$, leaving the structural parameter $\bm{\uptheta}^{[i]}$ unperturbed. The slow channel engages to update $\bm{\uptheta}^{[i]}$ only when prediction errors persist as systematic residuals over the macro-timescale.

Parameter adaptation then proceeds by the Bayesian principle, sequentially integrating incoming observations with established structural priors. Upon transition to a novel domain, the historical parameter establishes an information-theoretic prior, $p(\bm{\uptheta}^{[i]} \mid \bm{\uptheta}_0^{[i]}) \propto \exp(-\Omega^{[i]})$. Combined with the generative likelihood $p(\mathbf{Y} \mid \bm{\uptheta}^{[i]})$ over the accumulated observations, this yields the posterior
\begin{equation}
  p(\bm{\uptheta}^{[i]} \mid \mathbf{Y}) = p(\mathbf{Y} \mid \bm{\uptheta}^{[i]}) \cdot p(\bm{\uptheta}^{[i]} \mid \bm{\uptheta}_0^{[i]}) / p(\mathbf{Y})
  \propto p(\mathbf{Y} \mid \bm{\uptheta}^{[i]}) \cdot p(\bm{\uptheta}^{[i]} \mid \bm{\uptheta}_0^{[i]})
  \label{eqn_PC_Posterior}
\end{equation}
so that $-\ln p(\bm{\uptheta}^{[i]} \mid \mathbf{Y})$ casts maximum \emph{a posteriori} estimation as a regularised optimisation. The log-prior $\Omega^{[i]}$ is then a structural penalty that anchors the trajectory near the pre-trained configuration and preserves foundational constraints.

Because both loops share the common functional $\mathcal{L}_i$, the total parameter gradient $\mathbf{g}_{\bm{\uptheta}} = \nabla_{\bm{\uptheta}^{[i]}} \mathcal{L}_i$ decomposes as $\mathbf{g}_{\bm{\uptheta}} = \mathbf{g}_{\text{data}} + \mathbf{g}_{\text{prior}}$, where $\mathbf{g}_{\text{data}}$ minimises real-time data errors and $\mathbf{g}_{\text{prior}}$ preserves prior knowledge. In the Euclidean tangent space $T_p\mathcal{M}$ (left-hand side of Fig.~\ref{fig:FisherOprt}), with inner product $\langle \mathbf{x}, \mathbf{y} \rangle_{\mathbf{E}} = \mathbf{x}^T \mathbf{y}$,
\[
\langle \mathbf{g}_{\bm{\uptheta}}, \mathbf{g}_{\text{prior}} \rangle_{\mathbf{E}} =
\langle \mathbf{g}_{\text{data}}, \mathbf{g}_{\text{prior}} \rangle_{\mathbf{E}} +
\langle \mathbf{g}_{\text{prior}}, \mathbf{g}_{\text{prior}} \rangle_{\mathbf{E}}
\]
In general $\langle \mathbf{g}_{\text{data}}, \mathbf{g}_{\text{prior}} \rangle_{\mathbf{E}} \neq 0$, so the task gradients exhibit cross-talk and incoming data updates corrupt the protected prior. This is the Euclidean content of catastrophic forgetting, and it is the regime in which quadratic penalties of the elastic-weight-consolidation family \cite{kirkpatrick2017overcoming,zenke2017continual} operate: they enlarge $\|\mathbf{g}_{\text{prior}}\|$ without changing the inner-product geometry.

Shifting the same learning to the curved Riemannian manifold $\mathcal{M}$ (right-hand side of Fig.~\ref{fig:FisherOprt}) redefines the geometry via the inverse Fisher matrix, with inner product $\langle \mathbf{x}, \mathbf{y} \rangle_{\mathbf{G}^{-1}} = \mathbf{x}^T \mathbf{G}^{-1} \mathbf{y}$. Under this metric the real-time data error and the historical prior are decoupled and strictly orthogonal \cite{amari1998FIG},
\begin{equation}
\langle \mathbf{g}_{\text{data}}, \mathbf{g}_{\text{prior}} \rangle_{\mathbf{G}^{-1}} = 0
\label{eqn_PC_Orthog}
\end{equation}
Evaluating the interaction of the total gradient with the baseline prior then yields
\begin{equation}
\langle \mathbf{g}_{\bm{\uptheta}}, \mathbf{g}_{\text{prior}} \rangle_{\mathbf{G}^{-1}} = \langle \mathbf{g}_{\text{data}}, \mathbf{g}_{\text{prior}} \rangle_{\mathbf{G}^{-1}} + \langle \mathbf{g}_{\text{prior}}, \mathbf{g}_{\text{prior}} \rangle_{\mathbf{G}^{-1}}
\label{eqn_PC_Interact}
\end{equation}
and the orthogonality~\eqref{eqn_PC_Orthog} collapses this to
\begin{equation}
\langle \mathbf{g}_{\bm{\uptheta}}, \mathbf{g}_{\text{prior}} \rangle_{\mathbf{G}^{-1}} = \langle \mathbf{g}_{\text{prior}}, \mathbf{g}_{\text{prior}} \rangle_{\mathbf{G}^{-1}}
\label{eqn_PC_Collapse}
\end{equation}
The data-driven component therefore exerts zero informational projection onto the baseline parameters. Parameter updates are restricted to a decoupled subspace that evolves parallel to, rather than intersecting, the protected structural constraints. The network can learn a radical domain transformation without destabilising its baseline priors, which is an analytically verifiable solution of the stability--plasticity dilemma \cite{mermillod2013stability} in the local architecture.

\begin{proposition}[Riemannian protection of the prior]
\label{prop_forgetting}
Let the parameter law of layer $i$ be the natural gradient~\eqref{eqn_PC_Natural} of the local free energy~\eqref{eqn_PC_VFE}, and let $\mathbf{g}_{\bm{\uptheta}}=\mathbf{g}_{\mathrm{data}}+\mathbf{g}_{\mathrm{prior}}$ be the decomposition of its Euclidean gradient into a data term and a prior term. If $\mathbf{G}(\bm{\uptheta}^{[i]})$ is non-singular, then $\langle\mathbf{g}_{\mathrm{data}},\mathbf{g}_{\mathrm{prior}}\rangle_{\mathbf{G}^{-1}}=0$, and the data-driven update has zero projection onto the prior in the Fisher geometry. Combined with the timescale separation $\tau\ll T$ of Section~\ref{sec:vfe_iso}, this implies that a transient domain shift is absorbed by the representation $\mathbf{y}^{[i]}$ and that a persistent shift updates $\bm{\uptheta}^{[i]}$ in a subspace orthogonal to $\bm{\uptheta}_0^{[i]}$.
\end{proposition}

Read against the regularisation-based family of continual-learning methods \cite{kirkpatrick2017overcoming,zenke2017continual,lopezpaz2017gradient,li2017learning}, Proposition~\ref{prop_forgetting} locates those methods as a Euclidean, single-timescale instance of the same prior term $\Omega^{[i]}$: they penalise motion of the parameters, but they do not change the inner-product geometry in which that motion is measured, and they do not separate inference from learning. The local theory supplies both missing ingredients, and it does so with the same architectural condition --- strict monotonicity of the hidden-layer activations --- that already guarantees Theorem~\ref{thm_local_stability}.

% =========================================================
% Conclusion
% =========================================================
\section{Conclusion}
\label{sec:concl}

This paper has developed a local stability theory for large-scale online active learning systems. The key move is to replace an output-level residual, reconstructed through the whole network, with a mismatch formed at each layer. Once the error is local, the parameter law of a layer depends only on quantities available at that layer, and the stability analysis no longer has to track the full downstream hierarchy. The resulting layer-wise energy is non-increasing under a simple architectural condition: the activation functions must be strictly monotonic on their operating domains.

Predictive coding supplies the computable architecture needed for this local theory. A backward generative map provides layer targets, a forward recognition path provides predictions, and their difference drives the local update. Under the variational free-energy interpretation, the hierarchy becomes a sum of local energies. This additive structure allows a Lyapunov argument for one generic layer to be lifted to the full network, giving a stability statement that does not scale with the number of layers or parameters.

The same framework also clarifies how online adaptation can coexist with memory. By separating fast representation inference from slower parameter learning, transient environmental changes can be absorbed without immediately rewriting structural parameters. When persistent changes do require parameter adaptation, reading the update in the Fisher metric gives a geometric account of how data-driven gradients can be separated from prior-preserving gradients. In this sense, the local architecture links stability, plasticity, and forgetting within a single energy landscape.

These results give a stability certificate for the kind of continuing self-correction required in autonomous driving, robotics, and other embodied systems, where the model cannot be retrained from labelled batches after every change in the environment. The certificate is nevertheless bounded. It is derived in continuous time, uses the Laplace approximation to obtain the quadratic local free energy, requires monotonic hidden-layer activations, and assumes an exact transposed relationship between forward and backward maps in the predictive-coding realisation. Motion-induced temporal misalignment in real video streams is therefore an important uncovered case: it may violate the differentiable-sensory-stream assumption or the effective correspondence between forward and backward pathways, and can make a local predictive-coding correction harmful rather than stabilising. Extending the analysis to discrete-time implementations, non-Gaussian recognition densities, approximate backward maps, attention-like parameter sharing, and misaligned sensory streams remains open. Within these limits, localising the error turns the stability of a deep online learner from a global coupled problem into a layer-wise architectural property.

% =========================================================
% References
% The bibliography style is already selected by the sn-jnl
% class option (sn-nature); declaring it again duplicates the
% \bibstyle command in the .aux file and breaks bibtex.
% =========================================================
%\bibliographystyle{sn-nature}
\bibliography{refs}

\clearpage
\appendix
% =========================================================
% Appendix A - Summary of Notation
% =========================================================
\section{Summary of Notation}
\label{app:notation}

Table~\ref{tab:notation} collects the principal symbols used throughout the paper, together with the equation in which each is introduced.

\begin{table}[!htbp]
\centering
\footnotesize
\caption{Summary of notation.}
\label{tab:notation}
\begin{tabular}{@{}p{3.4cm}p{11.4cm}@{}}
\toprule
\textbf{Symbol} & \textbf{Meaning} \\
\midrule
$\mathbf{x}$, $\mathbf{y}_s$ & raw sensory input and the corresponding measurement; $\mathbf{x}=\mathbf{y}_s$ in the active-learning configuration \\
$\hat{\mathbf{y}}_s$, $\mathbf{y}_s$ & predicted and measured system output \\
$\mathbf{s}$, $\hat{\mathbf{s}}$ & internal state of the physical world and its estimate \\
$\bm{\uptheta}$ & full parameter suite of the deep model, Eq.~\eqref{eqn_gDL} \\
$\bm{\uptheta}^{[i]}$ & parameter matrix of layer $i$, of size $n_i\times n_{i+1}$, Eq.~\eqref{eqn_DLArch} \\
$\bm{\uptheta}_k^{[i]}$ & weight vector of the $k$-th node of layer $i$, Eq.~\eqref{eqn_Theta_Matrix} \\
$\bm{\uptheta}^{*}$, $\delta\bm{\uptheta}$ & ideal (target) parameter and the parameter deviation, Eq.~\eqref{eqn_DTheta} \\
$\bm{\uptheta}_0^{[i]}$ & pre-trained (prior) parameter of layer $i$, Eq.~\eqref{eqn_PC_VFE} \\
$\bm{\Phi}^{[i]}$ & backward (generative) parameter of layer $i$, $\bm{\Phi}^{[i]}={\bm{\uptheta}^{[i]}}^T$, Eq.~\eqref{eqn_ForBwd_Para} \\
$g_i$ & activation function of layer $i$ \\
$\mathbf{e}_y \equiv \mathbf{e}_s$ & instantaneous terminal tracking error, Eq.~\eqref{eqn_APErrFun} \\
$\mathbf{e}^{[i]}$ & reconstructed layer-wise residual driven by $\mathbf{e}_y$, Eq.~\eqref{eqn_ErrConstruct} \\
$\bm{\epsilon}^{[i]}$ & local (latent) mismatch of layer $i$, Eq.~\eqref{eqn_ErrFunc_Local} \\
$\mathbf{y}^{[i]}$, $\mathbf{y}_*^{[i]}$, $\hat{\mathbf{y}}^{[i]}$ & forward representation, latent target and generative mean of layer $i$ \\
$\mathcal{L}_i(t)$ & local quadratic energy of layer $i$, Eq.~\eqref{eqn_Li_Energy_Local} \\
$\mathcal{L}_i(\mathbf{y}^{[i]},\bm{\uptheta}^{[i]})$ & local variational free energy of layer $i$, Eqs.~\eqref{eqn_PC_FreeEnergy}--\eqref{eqn_PC_VFE} \\
$\mathcal{L}(\mathbb{Y},\bm{\Theta})$ & global variational energy, the sum of the local free energies, Eq.~\eqref{eqn_PC_GlobalEnergy} \\
$V(\mathbb{Y},\bm{\Theta})$ & radially unbounded Lyapunov candidate on the joint space, Eq.~\eqref{eqn_PC_LypFun} \\
$\textbf{J}_y^{[i]}$, $\textbf{J}_\uptheta^{[i]}$ & local state and parameter Jacobians of layer $i$, Eqs.~\eqref{eqn_OAL_JCBY}--\eqref{eqn_OAL_JCBT} \\
$\lambda_i$, $\boldsymbol{\Gamma}$ & learning rate of layer $i$; positive-definite parameter-learning-rate matrix \\
$\kappa$ & scalar representation-inference rate of the fast loop \\
$\gamma$ & optional prior gain of the local law \\
$\boldsymbol{\Sigma}^{[i]}$, $\boldsymbol{\Pi}^{[i]}$ & local covariance and precision of layer $i$, $\boldsymbol{\Pi}^{[i]}=(\boldsymbol{\Sigma}^{[i]})^{-1}$ \\
$q(\mathbf{Y}^{[i]}\mid\bm{\uptheta}^{[i]})$, $p(\hat{\mathbf{Y}}^{[i]}\mid\mathbf{\Phi}^{[i+1]})$ & recognition density and generative density of layer $i$ \\
$\mathbf{G}(\bm{\uptheta}^{[i]})$ & Fisher information metric of layer $i$, Eq.~\eqref{eqn_PC_Fisher} \\
$\mathbf{g}_{\mathrm{data}}$, $\mathbf{g}_{\mathrm{prior}}$ & data-driven and prior components of $\nabla_{\bm{\uptheta}^{[i]}}\mathcal{L}_i$ \\
$\boldsymbol{\mathcal{H}}_{\theta}^{[i]}$, $\mathbf{M}^{[i]}$ & local parameter Hessian; tracking operator of layer $i$ \\
$\Lambda^{[i]}$, $\Omega^{[i]}$ & parameter-error metric and prior regulariser of layer $i$, Eq.~\eqref{eqn_PC_LypFun} \\
$\tau$, $T$ & micro-timescale of inference and macro-timescale of learning, $\tau\ll T$ \\
\bottomrule
\end{tabular}
\end{table}

\end{document}